%% file: main.tex
\documentclass[10pt,twocolumn,letterpaper]{article}

\usepackage[pagenumbers]{cvpr} % To force page numbers, e.g. for an arXiv version

\input{preamble}

\definecolor{cvprblue}{rgb}{0.21,0.49,0.74}
\usepackage[pagebackref,breaklinks,colorlinks,allcolors=cvprblue]{hyperref}

\def\confName{CVPR}
\def\confYear{2027}

\title{CanoST: Learning Canonical Generative States\\for Continuous Space-Time Video Super-Resolution}

\author{
Geunhyuk Youk\textsuperscript{*}\\
KAIST\\
{\tt\small rmsgurkjg@kaist.ac.kr}
\and
Jeonghyeok Do\textsuperscript{*}\\
KAIST\\
{\tt\small ehwjdgur0913@kaist.ac.kr}
\and
Munchurl Kim\\
KAIST\\
{\tt\small mkimee@kaist.ac.kr}
}

\begin{document}
\maketitle

\renewcommand{\thefootnote}{\fnsymbol{footnote}}
\footnotetext[1]{These authors contributed equally.}
\renewcommand{\thefootnote}{\arabic{footnote}}

\begin{strip}
    \centering
    \captionsetup{type=figure,hypcap=false}

    \begin{subfigure}[t]{0.43\textwidth}
        \centering
        \includegraphics[width=\linewidth]{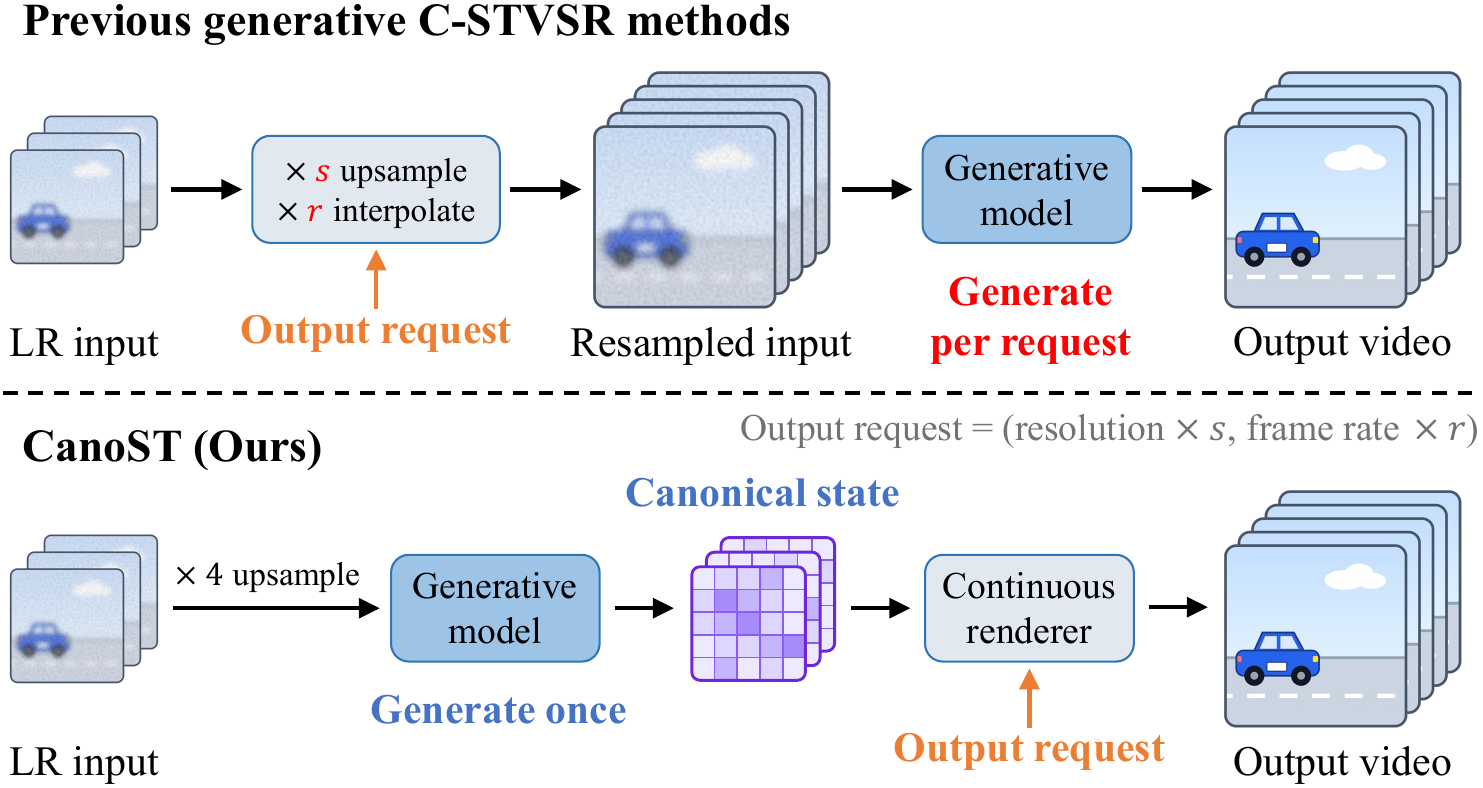}
        \caption{Request-dependent vs.\ request-independent generation.}
        \label{fig:teaser_a}
    \end{subfigure}\hfill
    \begin{subfigure}[t]{0.54\textwidth}
        \centering
        \includegraphics[width=\linewidth]{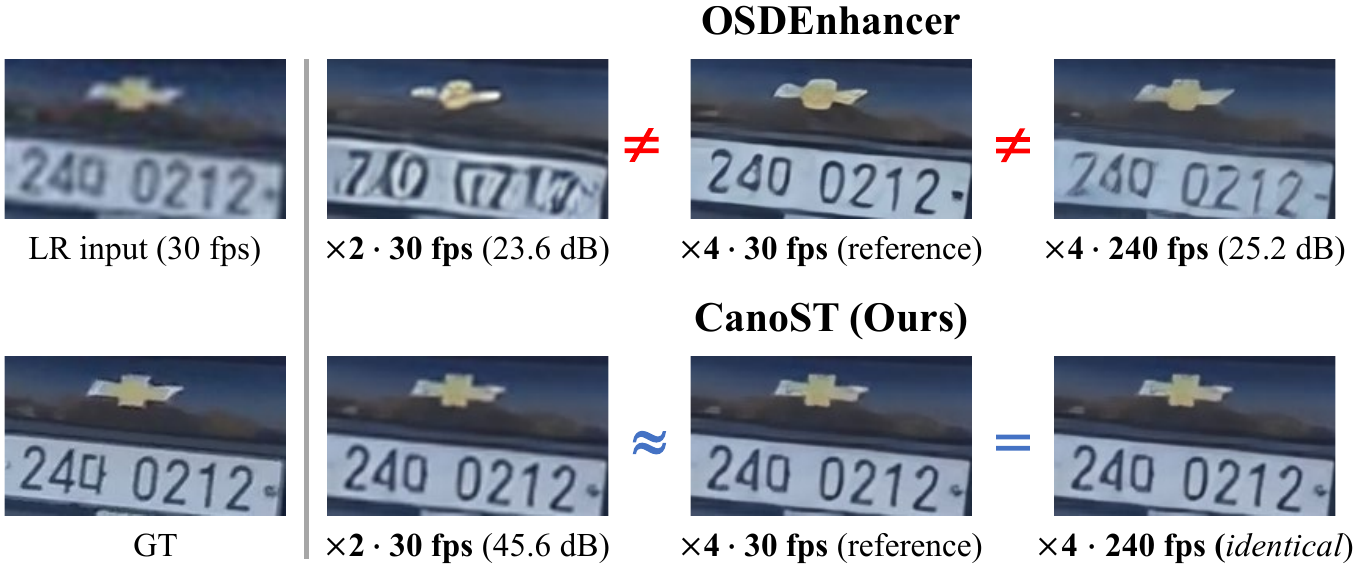}
        \caption{Same input and timestamp, different output requests.}
        \label{fig:teaser_b}
    \end{subfigure}
    \vspace{-1mm}
    \caption{(a) Existing generative C-STVSR methods generate separately for each output request (target spatial resolution and frame rate), whereas CanoST generates a canonical state once per input video and reuses it for rendering. (b) At the same input timestamp, changing the target resolution or frame rate alters the plate characters reconstructed by OSDEnhancer~\cite{wei2026osdenhancer}, while CanoST preserves their appearance. PSNR is computed against each method's own reference output after resolution matching to measure consistency, not fidelity to GT.}
    \label{fig:teaser}
\end{strip}
\input{sec/0_abstract}    
\input{sec/1_intro}
\input{sec/2_related_work}
\input{sec/3_method}
\input{sec/4_experiment}
\input{sec/5_conclusion}

{
    \small
    \bibliographystyle{ieeenat_fullname}
    \bibliography{main}
}

\clearpage

\input{sec/X_suppl}

\end{document}

%% file: preamble.tex
\usepackage{bm}
\usepackage{cuted}
\usepackage{xcolor}

\usepackage{booktabs}  % \toprule \midrule \bottomrule
\usepackage{multirow}  % \multirow (배율 칸 세로 병합)
\usepackage{makecell}  % \makecell (S×4 / T×6 두 줄 표기)

%% file: sec/0_abstract.tex
\begin{abstract}
\renewcommand{\endabstract}{\par}
\par\vspace{-2mm}
\noindent Continuous space-time video super-resolution (C-STVSR) reconstructs a low-resolution, low-frame-rate video at any target spatial resolution and frame rate, a pair we refer to as an output request. Existing generative C-STVSR methods repeat generation from the same input video at each target resolution and frame rate, increasing cost and allowing restored details to vary across requests. We propose \textbf{CanoST}, which runs a video diffusion model once per input video to produce a request-independent canonical generative state. The state combines the input frames restored with a fixed spatial upscaling factor and their multiscale VAE decoder features. A continuous renderer reconstructs outputs at arbitrary spatial resolutions and timestamps from this state. We further introduce \textbf{canonical-state adaptation}, which trains the generator through rendered outputs at intermediate timestamps and larger spatial upscaling factors, shaping the state to support these outputs even though it remains defined only at input timestamps. Experiments on five benchmarks demonstrate state-of-the-art perceptual quality, with LPIPS reductions of 11.9\%--24.9\% relative to the best competing result in each GoPro setting. Compared with the evaluated generative C-STVSR methods, CanoST improves temporal consistency and consistency across output requests while achieving a $1.8$--$4.5\times$ speedup over the fastest of these methods.
\end{abstract}

%% file: sec/1_intro.tex
\section{Introduction}
\label{sec:intro}

A video captures a continuous scene at a fixed spatial resolution and frame rate, yet zooming, frame-rate conversion, and slow-motion playback require outputs at different resolutions and frame rates. Continuous space-time video super-resolution (C-STVSR) addresses this need by reconstructing a low-resolution, low-frame-rate video at any target spatial resolution and frame rate, \textbf{a pair we refer to as an output request}. Regression-based C-STVSR methods~\cite{chen2022videoinr,chen2023motif,kim2025bfstvsr,becker2025v3stvsr}, however, may produce over-smoothed results at large spatial upscaling factors. Generative video super-resolution (VSR) methods~\cite{zhou2024upscaleavideo,yang2024mgldvsr,xie2025star,wang2026seedvr2,chen2025dove,zhuang2026flashvsr} synthesize realistic details with pretrained diffusion priors, but typically use a fixed spatial upscaling factor without increasing the frame rate. Recent generative C-STVSR methods~\cite{he2024venhancer,wei2026osdenhancer} extend these diffusion priors to arbitrary spatial and temporal upscaling by running generation directly at the target resolution and frame rate.

Fig.~\ref{fig:teaser_a} compares existing generative C-STVSR pipelines with ours. In OSDEnhancer~\cite{wei2026osdenhancer}, for example, the input is upsampled and interpolated to the target resolution and frame rate before generative restoration (Fig.~\ref{fig:teaser_a}, top). Each request therefore requires a separate generation from a differently resampled version of the same input video, which (i) may change synthesized details across requests and (ii) makes generation cost grow with the target resolution and frame rate. As shown for OSDEnhancer in Fig.~\ref{fig:teaser_b}, changing only the target frame rate from 30 to 240 fps alters the restored plate characters even at the same input timestamp. \textbf{The restored content at a given timestamp should remain consistent across target resolutions and frame rates}, a property we call \emph{cross-request consistency}.

\begin{figure}[t]
    \centering
    \includegraphics[width=\linewidth]{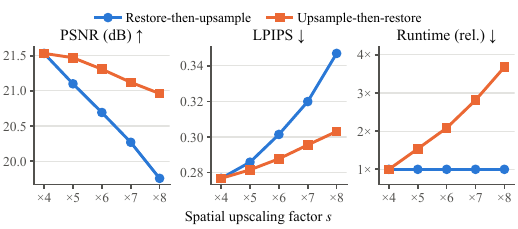}
    \vspace{-6mm}
    \caption{\textbf{Effect of upsampling order on fidelity and cost.} Using the same $\times4$ generative VSR model~\cite{zhuang2026flashvsr} on GoPro~\cite{nah2017deep}, upsample-then-restore yields higher fidelity but longer runtime than restore-then-upsample at the same target resolution.}
    \label{fig:motivation}
    \vspace{-4mm}
\end{figure}

A natural approach is therefore to run generation once and reuse its result across output requests. For spatial upscaling, however, simply upsampling the restored frames may limit fidelity at higher target resolutions. As shown in Fig.~\ref{fig:motivation}, for the same $\times4$ generative VSR model~\cite{zhuang2026flashvsr}, applying bicubic upsampling before restoration yields higher fidelity at large spatial upscaling factors than applying it after restoration, but requires more computation. Recent generative image super-resolution and spatial VSR methods instead use continuous decoding to reconstruct outputs at arbitrary target resolutions from a single generated latent~\cite{kim2024arbitrary,youk2026avsrdiff}, but this flexibility is limited to spatial resolution. Extending continuous decoding to intermediate timestamps additionally requires accounting for motion and visibility changes between input frames. A generator trained only to restore input frames at a fixed spatial upscaling factor is not explicitly optimized to support rendering at larger factors or intermediate timestamps. \textit{Can a generator be trained so that the result of a single generation supports high-quality rendering at arbitrary spatial resolutions and timestamps?}

In this paper, we propose \textbf{CanoST} (\textbf{Cano}nical generative states for C-\textbf{ST}VSR), which runs a video diffusion model once per input video to produce a request-independent canonical generative state (Fig.~\ref{fig:teaser_a}, bottom). The canonical state consists of (i) RGB frames restored with a fixed spatial upscaling factor and (ii) their multiscale VAE decoder features, both defined only at the input timestamps. From this state, a continuous renderer aligns and synthesizes RGB frames and features at intermediate timestamps, then reconstructs outputs at arbitrary spatial resolutions. We further introduce \textbf{canonical-state adaptation}, which trains the generator through rendered outputs at intermediate timestamps and larger spatial upscaling factors, shaping the state to support these outputs even though it remains defined only at the input timestamps.

Experiments across diverse datasets and space-time scales demonstrate that CanoST outperforms state-of-the-art (SOTA) regression-based and generative C-STVSR methods, as well as cascades of generative VSR and video frame interpolation (VFI), in perceptual quality. CanoST also achieves better temporal and cross-request consistency and faster inference than the evaluated generative C-STVSR methods. Controlled ablations show that retaining decoder features improves rendering quality, while canonical-state adaptation further improves perceptual quality and temporal consistency under the same generation budget. Our contributions are summarized as follows:
\begin{itemize}
    \item We propose \textbf{CanoST}, a generative C-STVSR framework that generates a request-independent canonical state once per input video and reconstructs outputs at arbitrary spatial resolutions and timestamps via a continuous renderer.

    \item We introduce \textbf{canonical-state adaptation}, which trains the generator through rendered outputs at intermediate timestamps and larger spatial upscaling factors, while the canonical state remains defined only at input timestamps.

    \item Extensive experiments demonstrate that CanoST achieves SOTA perceptual quality, with LPIPS reductions of 11.9\%--24.9\% relative to the best competing result in each GoPro setting. CanoST also achieves a $1.8$--$4.5\times$ speedup over the fastest evaluated generative C-STVSR baseline.
\end{itemize}

%% file: sec/2_related_work.tex
\section{Related Work}

\subsection{Continuous Space-Time Super-Resolution}
Regression-based C-STVSR methods represent videos as continuous functions queried at arbitrary spatial resolutions and timestamps. Temporal queries must draw on information across input frames despite motion and visibility changes. Existing approaches combine spatial decoding with continuous motion modeling~\cite{chen2022videoinr,chen2023motif}. Complementary advances in representation design employ spline and Fourier bases through separate spatial and temporal mappings or joint space-time fields~\cite{kim2025bfstvsr,becker2025v3stvsr}. Despite improved reconstruction accuracy and querying flexibility, these methods may produce over-smoothed textures at large spatial upscaling factors, where fine details are weakly constrained by the observations. In contrast, CanoST retains continuous querying while learning a request-independent canonical state with a pretrained generative prior for perceptually rich space-time restoration even at large upscaling factors.

\begin{figure*}[t]
    \centering
    \includegraphics[width=\textwidth]{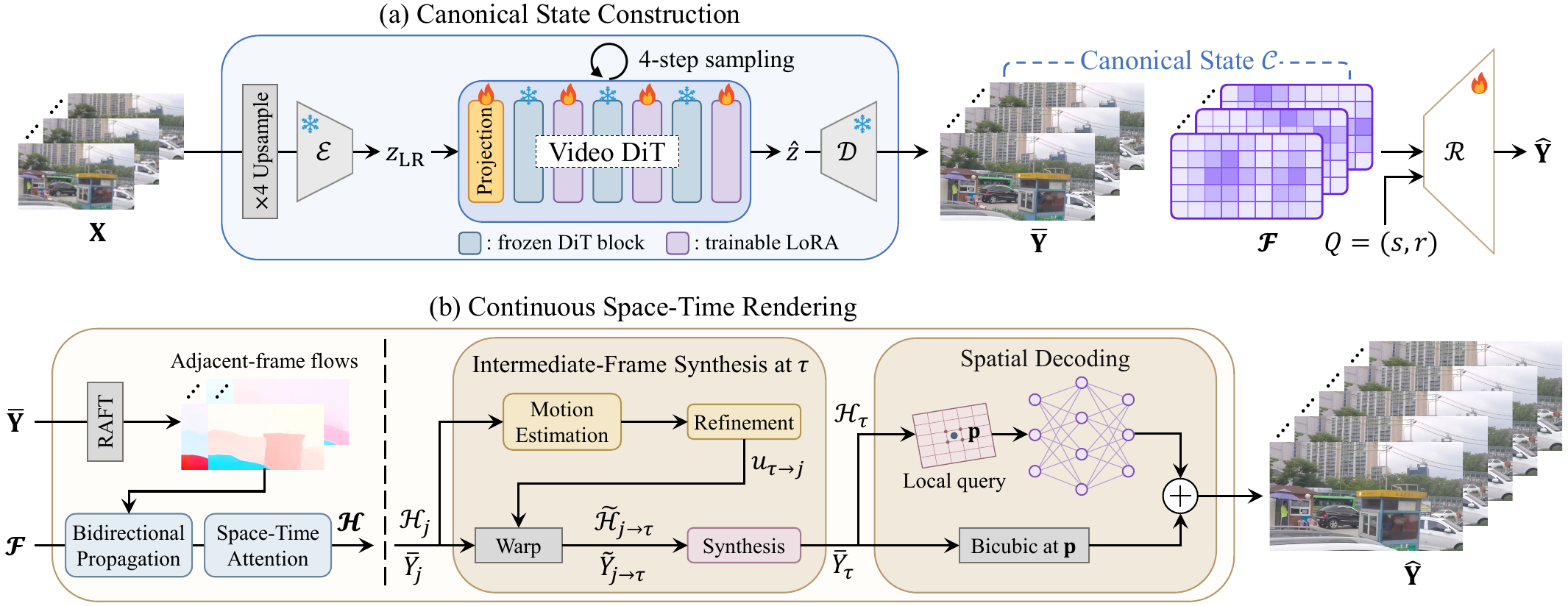}
    \caption{\textbf{Overview of CanoST.} (a) The generator constructs a request-independent canonical state of restored RGB frames and decoder features. (b) The renderer synthesizes intermediate frames and features and reconstructs outputs at arbitrary spatial resolutions.}
    \label{fig:network}
\end{figure*}

\subsection{Generative Video Restoration}
Generative video restoration aims to recover realistic textures while maintaining temporal coherence. Existing methods explore adversarial learning and pretrained diffusion priors for detail synthesis, together with temporal conditioning and motion-aware propagation to maintain consistency across frames~\cite{chan2022realbasicvsr,xu2025videogigagan,zhou2024upscaleavideo,yang2024mgldvsr,xie2025star}. Recent advances improve inference efficiency through one-step restoration and streaming, supported by adaptation, distillation, and adversarial post-training~\cite{chen2025dove,wang2026seedvr2,zhuang2026flashvsr,yan2026swiftvr}. These efforts primarily address spatial restoration at input timestamps.

Generative priors have also been extended to joint spatial and temporal restoration~\cite{he2024venhancer,wei2026osdenhancer,chen2026diffst}. These methods run generation directly at the target resolution and frame rate, making the generation cost grow with both. Even generative C-STVSR methods supporting arbitrary spatial and temporal upscaling~\cite{he2024venhancer,wei2026osdenhancer} repeat generation from the same input video for each output request, which increases the total generation cost and may change restored details across requests. CanoST instead generates a request-independent canonical state once per input video and renders outputs at arbitrary spatial resolutions and timestamps, improving consistency across requests.

\looseness=-1
\subsection{Continuous Decoding with Generative Priors}
Diffusion priors support arbitrary-scale restoration through coordinate-conditioned denoising or progressive upsampling~\cite{gao2023idm,bang2025casarbi}. Another approach decouples latent diffusion from output resolution using an implicit decoder for multi-resolution rendering and fine-tunes the diffusion model through the fixed decoder~\cite{kim2024arbitrary}. AVSR-Diff~\cite{youk2026avsrdiff} brings this separation to video through scale-agnostic denoising and temporally aligned continuous spatial decoding. These approaches support arbitrary spatial resolutions, but do not address queries at intermediate timestamps. Such queries require synthesizing intermediate frames as content moves and visibility changes, beyond maintaining coherence among restored input frames. CanoST addresses this problem with a request-independent canonical state and a continuous space-time renderer. Canonical-state adaptation trains the generator through rendered outputs at intermediate timestamps, while the state remains defined only at input timestamps.

%% file: sec/3_method.tex
\section{Method}

\subsection{Canonical State Formulation}
\label{sec:formulation}
Given a low-resolution (LR), low-frame-rate (LFR) video $\mathbf{X}=\{X_i\}_{i=1}^{N}\in\mathbb{R}^{N\times H\times W\times3}$, an output request is parameterized as $Q=(s,r)$, where $s$ and $r$ are arbitrary spatial and temporal upscaling factors that determine the target spatial resolution and frame rate relative to the input, respectively. The goal is to reconstruct $\widehat{\mathbf{Y}}=\{\widehat Y_i\}_{i=1}^{M}\in\mathbb{R}^{M\times sH\times sW\times3}$, where $M=\lfloor r(N-1)\rfloor+1$ is the number of output frames. Fig.~\ref{fig:network} shows the overall pipeline of CanoST. Using a request-independent canonical state, we formulate generation and rendering as:
\begin{equation}
    \mathcal C=\mathcal{G}(\mathbf{X}),
    \qquad
    \widehat{\mathbf{Y}}=\mathcal{R}(\mathcal C;Q),
    \label{eq:canonical_rendering}
\end{equation}
where $\mathcal{G}$ is a video diffusion generator that constructs the canonical state $\mathcal C$, and $\mathcal{R}$ is the continuous space-time renderer. For a given input video, $\mathcal C$ is generated once and reused across diverse output requests. Only rendering depends on $Q$, so the generation cost is independent of $Q$.

\subsection{Canonical State Construction}
\label{sec:construction}
As shown in Fig.~\ref{fig:network}, the generator $\mathcal{G}$ uses a frozen video VAE encoder $\mathcal{E}$, a diffusion transformer~\cite{peebles2023scalable}, and a frozen VAE decoder $\mathcal{D}$ to restore the input video. We retain the restored RGB frames and multiscale decoder features at the input timestamps as the canonical state for subsequent space-time rendering:
\begin{equation}
    \mathcal C=(\bar{\mathbf{Y}},\bm{\mathcal F}),
    \label{eq:canonical_state}
\end{equation}
where $\bar{\mathbf{Y}}\in\mathbb{R}^{N\times4H\times4W\times3}$ is the RGB video restored at a fixed reference resolution of $4H{\times}4W$, independent of $Q$. $\bm{\mathcal F}$ contains internal decoder feature sequences at half ($2H{\times}2W$) and full ($4H{\times}4W$) reference resolution, each with $N$ entries corresponding to the input timestamps. The RGB frames $\bar{\mathbf{Y}}$ serve as a base for rendering, while the features $\bm{\mathcal F}$ support intermediate-frame synthesis and continuous spatial decoding.

Following common practice in generative VSR~\cite{chen2025dove,zhuang2026flashvsr,wang2026seedvr2,sun2026dloral,liu2025ultravsr}, we bicubically upsample $\mathbf{X}$ to the fixed reference resolution, providing spatial support for detail synthesis (Fig.~\ref{fig:motivation}). The upsampled video is encoded without inserting intermediate frames. We construct $\mathcal C$ as:
\begin{equation}
\begin{aligned}
    z_{\mathrm{LR}} &= \mathcal{E}(\operatorname{Upsample}(\mathbf{X})),\\
    \hat z &= \mathcal S(z_{\mathrm{LR}}),\\
    (\bar{\mathbf{Y}},\bm{\mathcal F}) &= \mathcal{D}(\hat z),
\end{aligned}
\label{eq:state_construction}
\end{equation}
where $\operatorname{Upsample}$ denotes bicubic $\times4$ upsampling, and $\mathcal S$ denotes rectified-flow sampling~\cite{liu2022flow,lipman2022flow}.

We adapt a pretrained text-to-video diffusion transformer~\cite{wan2025wan} using low-rank adaptation (LoRA)~\cite{hu2021lora} and a trainable input projection. We initialize rectified-flow sampling with $z_{\mathrm{LR}}$. At each sampling step, the transformer receives the current latent and $z_{\mathrm{LR}}$ concatenated along the channel dimension. With deterministic VAE encoding and no random noise injection during sampling, the canonical state is a deterministic function of the input video.

\subsection{Continuous Space-Time Rendering}
\label{sec:rendering}
Given the canonical state $\mathcal C=(\bar{\mathbf{Y}},\bm{\mathcal F})$ obtained from Eq.~(\ref{eq:state_construction}), the renderer first refines $\bm{\mathcal F}$ across input frames and then synthesizes RGB frames at the reference resolution and corresponding multiscale features at intermediate timestamps. A spatial decoder reconstructs outputs at the target spatial resolution for both input and intermediate timestamps.

\vspace{-2mm}
\paragraph{Feature preparation.}
We first estimate optical flows between adjacent restored frames in $\bar{\mathbf{Y}}$ using RAFT~\cite{teed2020raft}. Following the bidirectional propagation strategy in VSR~\cite{chan2021basicvsr,chan2022basicvsr++}, we align and aggregate $\bm{\mathcal F}$ across input frames using these flows, then apply shifted-window space-time attention~\cite{liu2021swin,liu2022videoswin}. This produces refined features $\bm{\mathcal{H}}=\{\mathcal H_i\}_{i=1}^{N}$, where $\mathcal H_i$ contains the multiscale features at the $i$-th input timestamp. The refined features $\bm{\mathcal H}$ are computed independently of $Q$ and can be reused across requests.

\vspace{-2mm}
\paragraph{Intermediate-frame synthesis.}
For intermediate output timestamps determined by $r$, we estimate target-to-source flows for frame synthesis. Let $t_i$ denote the timestamp of input frame $X_i$. For an intermediate timestamp $\tau \in (t_i, t_{i+1})$, its relative position is $\alpha = (\tau - t_i)/(t_{i+1} - t_i)$. Conditioned on $\alpha$, a motion estimator initialized with pretrained RIFE weights~\cite{huang2022rife} predicts initial target-to-source flows from the adjacent restored frames $\bar Y_i$ and $\bar Y_{i+1}$ and the refined features $\bm{\mathcal H}$. The initial estimates are refined using local feature correlations to obtain the final flows $u_{\tau\rightarrow i}$ and $u_{\tau\rightarrow i+1}$. For $j\in\{i,i+1\}$, we warp both $\bar Y_j$ and $\mathcal H_j$ using $u_{\tau\rightarrow j}$ as:
\begin{equation}
\begin{aligned}
    \widetilde Y_{j\rightarrow\tau}
        &=\mathcal W(\bar Y_j,u_{\tau\rightarrow j}),\\
    \widetilde{\mathcal H}_{j\rightarrow\tau}
        &=\mathcal W(\mathcal H_j,u_{\tau\rightarrow j}),
\end{aligned}
\label{eq:joint_alignment}
\end{equation}
where $\mathcal W$ denotes backward warping, with normalized flows resampled to each RGB or feature resolution.

A synthesis network predicts a visibility mask $m_\tau$ and an RGB residual $\Delta Y_\tau$ from the aligned RGB frames and features in Eq.~(\ref{eq:joint_alignment}). The intermediate RGB frame $\bar Y_\tau$ at the reference resolution is synthesized as:
\begin{equation}
\begin{aligned}
    \bar Y_\tau
    ={}&(1-m_\tau)\odot\widetilde Y_{i\rightarrow\tau}\\
       &+m_\tau\odot\widetilde Y_{i+1\rightarrow\tau}
        +\Delta Y_\tau,
\end{aligned}
\label{eq:intermediate_rgb}
\end{equation}
where $\odot$ denotes element-wise multiplication, and $\Delta Y_\tau$ is temporally gated to vanish at $\tau=t_i$ and $\tau=t_{i+1}$. We similarly blend the aligned features and apply residual corrections at each feature resolution to obtain $\mathcal H_\tau$. At an input timestamp $\tau=t_i$, we skip temporal synthesis and set $(\bar Y_\tau,\mathcal H_\tau)=(\bar Y_i,\mathcal H_i)$, since re-synthesizing the restored frame from warped neighbors may introduce alignment errors such as ghosting. Both input and intermediate timestamps thus provide an RGB frame and multiscale features for spatial decoding.

\vspace{-2mm}
\paragraph{Continuous spatial decoding.}
For a normalized spatial coordinate $\mathbf p$ and spatial upscaling factor $s$, we reconstruct the output RGB value at timestamp $\tau$ as:
\begin{equation}
    \widehat{\mathbf{Y}}(\mathbf p,\tau;s)
    =
    \operatorname{Bicubic}(\bar Y_\tau,\mathbf p)
    +
    \mathcal{I}(\mathcal H_\tau;\mathbf p,s),
    \label{eq:spatial_rendering}
\end{equation}
where bicubic sampling of $\bar Y_\tau$ provides the RGB base, and $\mathcal{I}$ is a local implicit residual decoder~\cite{chen2021liif}. The decoder is conditioned on the output pixel size corresponding to $s$.

\subsection{Learning the Canonical State} \label{sec:learning}

We train CanoST in three stages: (i) generative restoration, (ii) renderer training, and (iii) canonical-state adaptation. Let $\theta$ denote the LoRA and input-projection parameters of the generator $\mathcal{G}_\theta$, and $\phi$ the trainable parameters of the renderer $\mathcal{R}_\phi$. The video VAE remains frozen in all stages.

\paragraph{Restoration and renderer training.}
We first train $\mathcal{G}_\theta$ using rectified-flow matching between paired degraded and clean latents, together with $L_1$, LPIPS~\cite{zhang2018unreasonable}, and DISTS~\cite{ding2020image} losses on the restored RGB frames $\bar{\mathbf{Y}}$. We then freeze $\mathcal{G}_\theta$ and train $\mathcal{R}_\phi$ on its canonical states $\mathcal C$ across spatial upscaling factors and at both input and intermediate timestamps. Renderer training uses reconstruction and perceptual losses, followed by adversarial fine-tuning~\cite{goodfellow2014generative}.

\paragraph{Canonical-state adaptation.}
Initial restoration training supervises $\mathcal{G}_\theta$ only at input timestamps and the fixed reference resolution. The resulting canonical state $\mathcal C$ is therefore not explicitly optimized for rendering at intermediate timestamps or larger spatial upscaling factors. To adapt the state to these outputs, we fix the trained renderer $\mathcal{R}_{\phi^\star}$ and train $\mathcal{G}_\theta$ through rendered-output supervision. Supervision covers input and intermediate timestamps and multiple spatial upscaling factors, including $s>4$. The adaptation objective is defined as:
\begin{equation}
\min_{\theta}\,\mathbb{E}_{\mathbf{X},\mathbf{Y},Q}\big[\ell(\mathcal{R}_{\phi^\star}(\mathcal{G}_\theta(\mathbf{X});Q),\mathbf{Y})\big]+\lambda_{\mathrm{rest}}\mathcal{L}_{\mathrm{rest}}(\theta),
\label{eq:canonical_adaptation}
\end{equation}
where $\mathbf{Y}$ is the ground-truth (GT) video corresponding to $\mathbf{X}$ and request $Q$, $\ell$ denotes the loss between the rendered output and GT, and $\lambda_{\mathrm{rest}}$ weights the first-stage restoration losses $\mathcal L_{\mathrm{rest}}$, retained to preserve restoration quality at input timestamps and the reference resolution.

GT frames at intermediate timestamps supervise the canonical state $\mathcal C$ through its rendered outputs, even though the state remains defined only at input timestamps. Gradients propagate through the fixed renderer $\mathcal{R}_{\phi^\star}$ and VAE decoder $\mathcal D$ to update $\theta$, adapting both $\bar{\mathbf{Y}}$ and $\bm{\mathcal F}$ while keeping generation at the fixed reference resolution and input timestamps. Complete loss definitions and stage-specific training settings are provided in the \textit{Suppl}.

%% file: sec/4_experiment.tex
\input{tabs/table1}

\section{Experiments}

\subsection{Experimental Setup}

\paragraph{Implementation details.}
We build the generator on Wan2.1-T2V-1.3B~\cite{wan2025wan} with a LoRA~\cite{hu2021lora} rank of 128. We use AdamW~\cite{loshchilov2017decoupled} with a batch size of 8 and 17-frame input sequences. The generator $\mathcal{G}_\theta$ is first trained for 30K iterations with a base learning rate of $10^{-4}$. The renderer $\mathcal{R}_\phi$ is trained for 20K iterations with a learning rate decreasing from $10^{-4}$ to $10^{-5}$, followed by 3K iterations of adversarial fine-tuning~\cite{goodfellow2014generative} at a fixed learning rate of $5\times10^{-5}$. Canonical-state adaptation is performed for 2K iterations with a base learning rate of $2\times10^{-5}$. Cosine annealing~\cite{loshchilov2016sgdr} is used for all stages except adversarial fine-tuning. During renderer training and canonical-state adaptation, we sample the spatial upscaling factor $s$ from the continuous range $[1,8]$, while generation uses a fixed spatial upscaling factor of $4$. We use four Euler sampling steps for inference.

\paragraph{Datasets.}
We train CanoST on the training splits of Adobe240~\cite{su2017adobe} and REDS (120 fps)~\cite{nah2019ntire}, together with HQ-VSR~\cite{chen2025dove}, and additionally use DIV2K~\cite{agustsson2017ntire} for renderer training. For Adobe240 and REDS, we construct 30 fps LFR inputs by temporal subsampling and supervise outputs at both input and intermediate timestamps with $r\in\{2,4,8\}$ and $r\in\{1,2,4\}$, respectively. HQ-VSR and DIV2K are used only for input-frame supervision. Spatial degradations are synthesized using the RealBasicVSR~\cite{chan2022realbasicvsr} pipeline. We evaluate on GoPro~\cite{nah2017deep}, the Adobe240 test split, UDM10~\cite{yi2019progressive}, SPMCS~\cite{tao2017detail}, and YouHQ40~\cite{zhou2024upscaleavideo}. On GoPro, we report all combinations of $s\in\{4,8\}$ and $r\in\{4,8\}$. For Adobe240, we report $s\in\{4,8\}$ with $r=4$; for UDM10, SPMCS, and YouHQ40, we use $(s,r)=(4,2)$. For evaluation, LFR inputs are obtained by temporally subsampling the degraded test videos by a factor of $r$.

\vspace{-3mm}
\paragraph{Evaluation metrics.}
We assess reconstruction accuracy using PSNR and SSIM~\cite{wang2004image}, and perceptual quality using LPIPS~\cite{zhang2018unreasonable} and DISTS~\cite{ding2020image}. Temporal consistency is evaluated using tLPIPS and tOF~\cite{chu2020learning}. Unless otherwise specified, all metrics are computed over the full output sequences, including frames at both input and intermediate timestamps.

\begin{figure}[t]
    \centering
    \includegraphics[width=\linewidth]{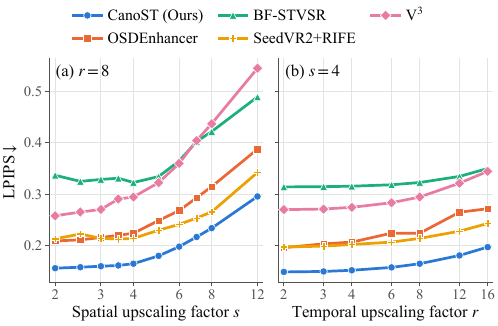}
    \vspace{-6mm}
    \caption{\textbf{Comparison across space-time scales.} LPIPS on GoPro with varying (a) $s$ at $r=8$ and (b) $r$ at $s=4$.}
    \label{fig:scale_lpips}
    \vspace{-2mm}
\end{figure}

\input{tabs/table2}

\subsection{Comparison with State-of-the-Art Methods}

\paragraph{Compared methods.}
We compare CanoST with regression-based C-STVSR methods (BF-STVSR~\cite{kim2025bfstvsr} and V$^3$~\cite{becker2025v3stvsr}) and generative C-STVSR methods (VEnhancer~\cite{he2024venhancer} and OSDEnhancer~\cite{wei2026osdenhancer}). We also evaluate 12 cascades (VSR followed by VFI) combining four generative VSR models (SeedVR2~\cite{wang2026seedvr2}, DOVE~\cite{chen2025dove}, FlashVSR~\cite{zhuang2026flashvsr}, and SwiftVR~\cite{yan2026swiftvr}) with three VFI methods (RIFE~\cite{huang2022rife}, EMA-VFI~\cite{zhang2023extracting}, and BiM-VFI~\cite{seo2025bim}). We retrain the regression-based C-STVSR baselines using our degradation pipeline. For $s=8$, the cascades bicubically upsample the LR inputs by $\times2$ before applying $\times4$ generative restoration (upsample-then-restore), so that fine details are synthesized at the target spatial resolution. This ordering achieves better overall restoration quality than restore-then-upsample across all evaluated datasets, consistent with Fig.~\ref{fig:motivation}.

\begin{figure*}[t]
    \centering
    \includegraphics[width=\textwidth]{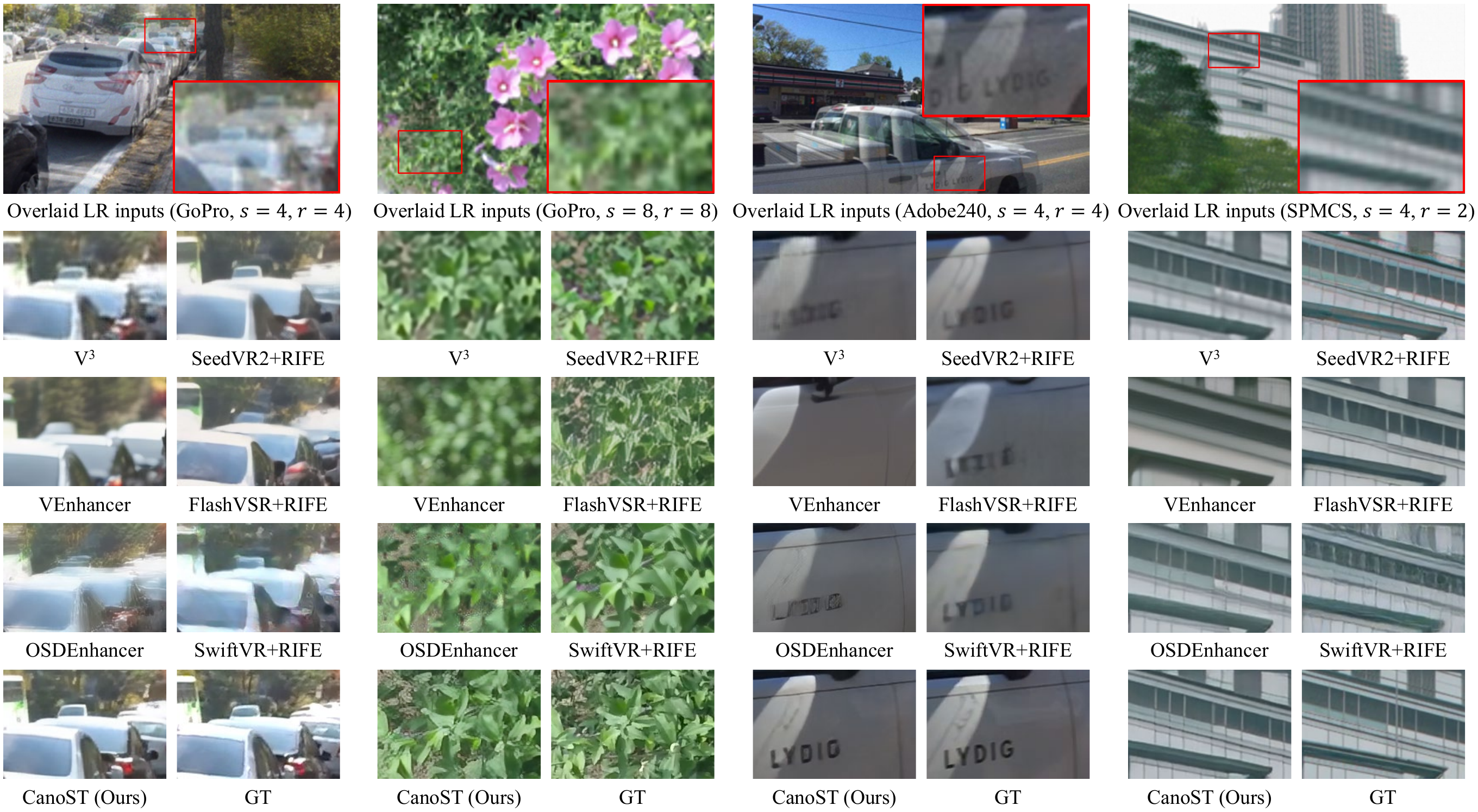}
    \caption{\textbf{Qualitative comparison of intermediate frames across datasets and space-time scales.} CanoST reconstructs details and structures that more closely match the GT than the competing methods.}
    \vspace{-2mm}
    \label{fig:qualitative}
\end{figure*}

\vspace{-4mm}
\paragraph{Quantitative comparison.}
Table~\ref{tab:gopro} reports results on GoPro across four space-time scale combinations. CanoST achieves the lowest LPIPS, DISTS, tLPIPS, and tOF among all compared methods in every setting. Relative to the best competing result for each metric and setting, it reduces LPIPS by 11.9\% to 24.9\% and DISTS by 15.9\% to 27.6\%. These gains persist at $s=8$, although CanoST generates its canonical state with a fixed spatial upscaling factor of $4$ while the generative baselines generate at the target resolution. Fig.~\ref{fig:scale_lpips} extends the LPIPS comparison on GoPro to spatial upscaling factors from $2$ to $12$ at $r=8$ and temporal upscaling factors from $2$ to $16$ at $s=4$. CanoST achieves the lowest LPIPS across all evaluated scales, including non-integer $s$ and factors beyond the training range ($s=12$ and $r\in\{12,16\}$). Full results and additional evaluations on real-world datasets are provided in the \textit{Suppl}.

Table~\ref{tab:datasets} shows that these gains extend to Adobe240, YouHQ40, UDM10, and SPMCS. CanoST achieves the lowest LPIPS, DISTS, and tLPIPS across all five settings, and the lowest tOF in four of them. Across both tables, CanoST also achieves the highest PSNR and SSIM among generative methods in most settings. These results demonstrate competitive reconstruction fidelity alongside consistent improvements in perceptual quality and temporal consistency across datasets and space-time scales.

\vspace{-2mm}
\paragraph{Qualitative comparison.}
Fig.~\ref{fig:qualitative} presents representative reconstructions of intermediate frames across datasets and space-time scales. CanoST recovers fine details and structures that more closely match the GT, whereas competing methods often produce over-smoothed textures, blurred boundaries, or details inconsistent with the GT.

\subsection{Efficiency and Consistency}
\label{sec:efficiency_consistency}

\paragraph{Inference efficiency.}
Table~\ref{tab:runtime} reports end-to-end output FPS for a fixed input. CanoST is the fastest in all settings, despite using four sampling steps compared with one for OSDEnhancer~\cite{wei2026osdenhancer} and SeedVR2~\cite{wang2026seedvr2}. Generation runs once at the input timestamps and the reference resolution, allowing its cost to be shared across more output frames. Thus, FPS increases with $r$, as also observed for the regression-based V$^3$~\cite{becker2025v3stvsr}. Peak memory remains at 29.6\,GiB at both $s=4$ and $s=8$. In contrast, VEnhancer~\cite{he2024venhancer} and OSDEnhancer~\cite{wei2026osdenhancer} generate at the output timestamps and target resolution. OSDEnhancer's FPS stays nearly constant across $r$, while peak memory across all generative baselines increases by a factor of $1.7$--$2.1$ from $s=4$ to $s=8$.

\input{tabs/table3}

\vspace{-4mm}

\paragraph{Cross-request consistency.}
Table~\ref{tab:consistency} shows that CanoST achieves substantially higher consistency across output requests than the compared generative C-STVSR baselines. For this evaluation, each request is processed in a separate inference run, with CanoST deterministically recomputing its canonical state from the same input. In temporal-only comparisons, the outputs of CanoST are identical at input timestamps and nearly identical at shared intermediate timestamps, consistent with Fig.~\ref{fig:teaser_b}. CanoST also maintains higher agreement across spatial scales, including at intermediate timestamps when spatial resolution and frame rate change together.

\input{tabs/table4}

\subsection{Ablation Study}
\label{sec:ablation}

We ablate the design and adaptation of the canonical state on GoPro with $s\in\{4,8\}$ and $r=8$. Table~\ref{tab:ablation} reports LPIPS and DISTS separately for input and intermediate frames, and tLPIPS and tOF over the full output sequences. All variants share the same generation budget: the canonical state is generated with a fixed spatial upscaling factor of $4$ and four sampling steps.

\vspace{-2mm}
\paragraph{Canonical-state design.}
Table~\ref{tab:ablation}(a) compares three rendering variants using the same generator outputs before adaptation. The \textit{RGB cascade} interpolates the restored frames with RIFE~\cite{huang2022rife} and bicubically resizes them to the target spatial resolution. The \textit{RGB-only renderer} replaces the decoder features with features extracted from the restored RGB frames by a learned encoder, whereas the \textit{full renderer} uses the canonical state $(\bar{\mathbf{Y}},\bm{\mathcal F})$. The two learned renderers are otherwise identical in architecture, losses, and training schedule.

The RGB-only renderer improves over the RGB cascade, particularly in temporal consistency (tOF from 0.4859 to 0.2884 at $s=8$). Incorporating decoder features further improves all metrics at both scales, with larger perceptual gains beyond the reference resolution: at $s=8$, intermediate-frame LPIPS drops from 0.2856 to 0.2413, compared with 0.1738 to 0.1705 at $s=4$. Since all variants share identical generator outputs, these gains reflect the rendering design and access to decoder features.

\input{tabs/table5}

\vspace{-2mm}
\paragraph{Canonical-state adaptation.}
Table~\ref{tab:ablation}(b) examines how rendered-output supervision shapes the canonical state. All variants start from the same generator and keep the full renderer fixed. \textit{Input timestamps only} uses the same distribution of $s$ as full adaptation but supervises rendered outputs only at input timestamps. The \textit{w/o $s{>}4$ supervision} variant keeps the same timestamps as full adaptation but replaces supervision at $s>4$ with supervision at the reference scale ($s=4$). All adapted variants share the same optimization schedule, restoration losses $\mathcal L_{\mathrm{rest}}$, and supervision budget.

Adapting only at input timestamps improves LPIPS and DISTS for both input and intermediate frames, but increases tLPIPS at both scales ($0.0114 \to 0.0120$ at $s=4$ and $0.0133 \to 0.0135$ at $s=8$). Adding intermediate-timestamp supervision under the same spatial-scale distribution further improves intermediate-frame quality and lowers tLPIPS to 0.0107 and 0.0119, respectively. Without $s>4$ supervision, adaptation remains competitive at $s=4$, but falls behind full adaptation on all metrics at $s=8$. Full adaptation is the only variant that improves every reported metric at both scales over no adaptation. These results support the benefits of supervision at intermediate timestamps and larger spatial upscaling factors for adapting a state defined only at input timestamps, under the same generation budget.

\begin{figure}[t]
    \centering
    \includegraphics[width=\linewidth]{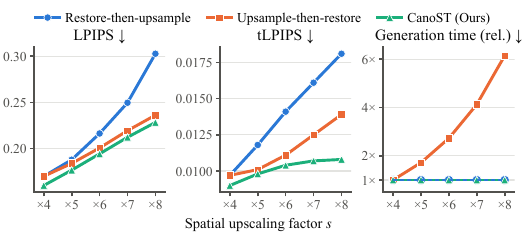}
    \vspace{-6mm}
    \caption{\textbf{Restoration quality and generation cost across spatial scales on GoPro ($r{=}1$) with our generator.}}
    \label{fig:grid_sweep}
    \vspace{-2mm}
\end{figure}

\vspace{-3mm}
\paragraph{Generation resolution.}
Fig.~\ref{fig:grid_sweep} revisits the trade-off in Fig.~\ref{fig:motivation} on GoPro at $r=1$. We compare the final CanoST with two RGB baselines that use our generator $\mathcal{G}_\theta$ before canonical-state adaptation. \textit{Restore-then-upsample} generates at the fixed $\times4$ reference resolution before bicubic upsampling, whereas \textit{upsample-then-restore} bicubically upsamples the input before generating at the target resolution. CanoST achieves lower LPIPS and tLPIPS than both baselines across $s=4$--$8$, with nearly constant generation time. At $s=8$, target-resolution generation requires approximately $6.2\times$ the generation time of CanoST. Together with Table~\ref{tab:ablation}, these results show that canonical-state design and adaptation improve perceptual quality and temporal consistency without increasing the generation resolution.

%% file: tabs/table1.tex
\begin{table*}[t!]
\centering
\caption{Quantitative comparison on GoPro~\cite{nah2017deep}. $^\dagger$ denotes models retrained using the RealBasicVSR~\cite{chan2022realbasicvsr} degradation pipeline. Best and second-best results are highlighted in \textbf{\textcolor{red}{red}} and \underline{\textcolor{blue}{blue}}, respectively.}\label{tab:gopro}
\vspace{-2mm}
\scriptsize
\setlength{\tabcolsep}{1.5pt}
\renewcommand{\arraystretch}{1.0}
\setlength{\aboverulesep}{1.2pt}
\setlength{\belowrulesep}{1.6pt}
\resizebox{\textwidth}{!}{%
\begin{tabular}{ll*{2}{c}@{\hspace{4pt}}*{3}{c}@{\hspace{4pt}}*{3}{c}@{\hspace{4pt}}*{3}{c}@{\hspace{4pt}}*{3}{c}@{\hspace{4pt}}*{3}{c}}
\toprule
\multirow{3}{*}{Scale} & \multirow{3}{*}{Metric} & \multicolumn{2}{c}{C-STVSR} & \multicolumn{12}{c}{Generative VSR + VFI} & \multicolumn{3}{c}{Generative C-STVSR} \\
\cmidrule(lr){3-4} \cmidrule(lr){5-16} \cmidrule(lr){17-19}
 & & \multirow{2}{*}{BF-STVSR$^\dagger$} & \multirow{2}{*}{V$^3{}^\dagger$} & \multicolumn{3}{c}{SeedVR2} & \multicolumn{3}{c}{DOVE} & \multicolumn{3}{c}{FlashVSR} & \multicolumn{3}{c}{SwiftVR} & \multirow{2}{*}{VEnhancer} & \multirow{2}{*}{OSDEnhancer} & \multirow{2}{*}{\textbf{CanoST}} \\
\cmidrule(lr){5-7} \cmidrule(lr){8-10} \cmidrule(lr){11-13} \cmidrule(lr){14-16}
 & & & & RIFE & EMA-VFI & BiM-VFI & RIFE & EMA-VFI & BiM-VFI & RIFE & EMA-VFI & BiM-VFI & RIFE & EMA-VFI & BiM-VFI & & & \\
\midrule
\multirow{6}{*}{\begin{tabular}{@{}c@{}}$s=4$\\$r=4$\end{tabular}} & PSNR$\uparrow$ & \underline{\textcolor{blue}{26.88}} & \textbf{\textcolor{red}{28.40}} & 25.76 & 26.03 & 25.73 & 25.74 & 25.86 & 25.76 & 22.42 & 22.63 & 22.39 & 23.24 & 23.55 & 23.27 & 21.74 & 25.59 & 26.57 \\
 & SSIM$\uparrow$ & 0.7863 & \textbf{\textcolor{red}{0.8329}} & 0.7734 & 0.7764 & 0.7751 & 0.7608 & 0.7701 & 0.7634 & 0.6109 & 0.6294 & 0.6117 & 0.6533 & 0.6753 & 0.6567 & 0.6405 & 0.7549 & \underline{\textcolor{blue}{0.7874}} \\
 & LPIPS$\downarrow$ & 0.3154 & 0.2742 & \underline{\textcolor{blue}{0.2018}} & 0.2100 & 0.2050 & 0.2262 & 0.2394 & 0.2275 & 0.2814 & 0.2762 & 0.2831 & 0.2601 & 0.2556 & 0.2593 & 0.4046 & 0.2064 & \textbf{\textcolor{red}{0.1515}} \\
 & DISTS$\downarrow$ & 0.1701 & 0.1623 & 0.1092 & 0.1151 & 0.1111 & 0.1193 & 0.1261 & 0.1176 & 0.1332 & 0.1324 & 0.1345 & 0.1203 & 0.1234 & 0.1213 & 0.1781 & \underline{\textcolor{blue}{0.1010}} & \textbf{\textcolor{red}{0.0757}} \\
 & tLPIPS$\downarrow$ & 0.0204 & 0.0195 & \underline{\textcolor{blue}{0.0093}} & 0.0195 & 0.0100 & 0.0094 & 0.0328 & 0.0100 & 0.0120 & 0.0229 & 0.0135 & 0.0159 & 0.0348 & 0.0170 & 0.0214 & 0.0104 & \textbf{\textcolor{red}{0.0082}} \\
 & tOF$\downarrow$ & 0.1851 & \underline{\textcolor{blue}{0.1548}} & 0.2085 & 0.1813 & 0.1896 & 0.2477 & 0.2440 & 0.2163 & 0.2716 & 0.2408 & 0.2403 & 0.3998 & 0.4606 & 0.4116 & 0.3951 & 0.2533 & \textbf{\textcolor{red}{0.1272}} \\
\midrule
\multirow{6}{*}{\begin{tabular}{@{}c@{}}$s=4$\\$r=8$\end{tabular}} & PSNR$\uparrow$ & \underline{\textcolor{blue}{25.80}} & \textbf{\textcolor{red}{27.39}} & 24.18 & 24.72 & 24.20 & 24.92 & 25.12 & 24.97 & 21.64 & 22.04 & 21.66 & 22.40 & 22.77 & 22.47 & 20.40 & 24.80 & 25.51 \\
 & SSIM$\uparrow$ & \underline{\textcolor{blue}{0.7627}} & \textbf{\textcolor{red}{0.8128}} & 0.7270 & 0.7543 & 0.7303 & 0.7448 & 0.7567 & 0.7476 & 0.5905 & 0.6239 & 0.5938 & 0.6271 & 0.6563 & 0.6318 & 0.5921 & 0.7284 & 0.7563 \\
 & LPIPS$\downarrow$ & 0.3226 & 0.2943 & \underline{\textcolor{blue}{0.2137}} & 0.2318 & 0.2178 & 0.2377 & 0.2730 & 0.2420 & 0.2849 & 0.2977 & 0.2888 & 0.2822 & 0.2946 & 0.2818 & 0.4320 & 0.2238 & \textbf{\textcolor{red}{0.1643}} \\
 & DISTS$\downarrow$ & 0.1701 & 0.1653 & 0.1082 & 0.1224 & 0.1115 & 0.1259 & 0.1492 & 0.1286 & 0.1257 & 0.1377 & 0.1284 & 0.1301 & 0.1370 & 0.1287 & 0.1850 & \underline{\textcolor{blue}{0.1067}} & \textbf{\textcolor{red}{0.0773}} \\
 & tLPIPS$\downarrow$ & 0.0230 & 0.0221 & 0.0192 & 0.0210 & 0.0186 & 0.0154 & 0.0306 & 0.0147 & 0.0122 & 0.0227 & 0.0126 & 0.0157 & 0.0311 & 0.0162 & 0.0231 & \underline{\textcolor{blue}{0.0119}} & \textbf{\textcolor{red}{0.0107}} \\
 & tOF$\downarrow$ & 0.2949 & \underline{\textcolor{blue}{0.2617}} & 0.3089 & 0.2840 & 0.2859 & 0.3207 & 0.2976 & 0.2889 & 0.3580 & 0.3510 & 0.3320 & 0.4500 & 0.5251 & 0.4380 & 0.8044 & 0.3119 & \textbf{\textcolor{red}{0.2265}} \\
\midrule
\multirow{6}{*}{\begin{tabular}{@{}c@{}}$s=8$\\$r=4$\end{tabular}} & PSNR$\uparrow$ & 23.83 & \textbf{\textcolor{red}{25.59}} & 23.90 & 23.92 & 23.76 & 23.68 & 23.77 & 23.70 & 21.80 & 21.96 & 21.77 & 21.89 & 22.14 & 21.91 & 21.94 & 23.26 & \underline{\textcolor{blue}{23.99}} \\
 & SSIM$\uparrow$ & \underline{\textcolor{blue}{0.7025}} & \textbf{\textcolor{red}{0.7445}} & 0.6797 & 0.6929 & 0.6812 & 0.6764 & 0.6860 & 0.6793 & 0.5719 & 0.5879 & 0.5725 & 0.5764 & 0.5972 & 0.5790 & 0.6378 & 0.6484 & 0.6938 \\
 & LPIPS$\downarrow$ & 0.4188 & 0.4240 & \underline{\textcolor{blue}{0.2609}} & 0.2673 & 0.2628 & 0.3332 & 0.3406 & 0.3315 & 0.3074 & 0.3040 & 0.3086 & 0.3222 & 0.3149 & 0.3207 & 0.5562 & 0.3017 & \textbf{\textcolor{red}{0.2230}} \\
 & DISTS$\downarrow$ & 0.2112 & 0.2167 & 0.1307 & 0.1351 & 0.1310 & 0.1674 & 0.1682 & 0.1611 & 0.1371 & 0.1368 & 0.1379 & 0.1398 & 0.1394 & 0.1399 & 0.2676 & \underline{\textcolor{blue}{0.1273}} & \textbf{\textcolor{red}{0.1016}} \\
 & tLPIPS$\downarrow$ & 0.0228 & 0.0238 & \underline{\textcolor{blue}{0.0128}} & 0.0224 & 0.0132 & 0.0140 & 0.0421 & 0.0162 & 0.0158 & 0.0227 & 0.0169 & 0.0186 & 0.0346 & 0.0198 & 0.0311 & 0.0133 & \textbf{\textcolor{red}{0.0114}} \\
 & tOF$\downarrow$ & 0.2057 & 0.1918 & 0.2179 & \underline{\textcolor{blue}{0.1850}} & 0.1937 & 0.2859 & 0.2936 & 0.2555 & 0.2740 & 0.2470 & 0.2458 & 0.4339 & 0.5005 & 0.4529 & 0.4494 & 0.3092 & \textbf{\textcolor{red}{0.1608}} \\
\midrule
\multirow{6}{*}{\begin{tabular}{@{}c@{}}$s=8$\\$r=8$\end{tabular}} & PSNR$\uparrow$ & 23.42 & \textbf{\textcolor{red}{25.15}} & 22.91 & 23.38 & 22.93 & 23.49 & \underline{\textcolor{blue}{23.65}} & 23.54 & 21.28 & 21.61 & 21.30 & 21.45 & 21.77 & 21.50 & 20.77 & 22.83 & 23.47 \\
 & SSIM$\uparrow$ & 0.6912 & \textbf{\textcolor{red}{0.7340}} & 0.6540 & 0.6824 & 0.6573 & 0.6818 & \underline{\textcolor{blue}{0.6939}} & 0.6850 & 0.5658 & 0.5965 & 0.5687 & 0.5680 & 0.5968 & 0.5718 & 0.6077 & 0.6342 & 0.6773 \\
 & LPIPS$\downarrow$ & 0.4219 & 0.4372 & \underline{\textcolor{blue}{0.2653}} & 0.2807 & 0.2673 & 0.3284 & 0.3565 & 0.3298 & 0.3072 & 0.3223 & 0.3106 & 0.3379 & 0.3465 & 0.3366 & 0.5705 & 0.3146 & \textbf{\textcolor{red}{0.2336}} \\
 & DISTS$\downarrow$ & 0.2110 & 0.2178 & \underline{\textcolor{blue}{0.1240}} & 0.1383 & 0.1258 & 0.1678 & 0.1860 & 0.1663 & 0.1324 & 0.1453 & 0.1344 & 0.1495 & 0.1520 & 0.1469 & 0.2750 & 0.1325 & \textbf{\textcolor{red}{0.1043}} \\
 & tLPIPS$\downarrow$ & 0.0251 & 0.0261 & 0.0174 & 0.0238 & 0.0189 & 0.0172 & 0.0363 & 0.0195 & 0.0185 & 0.0254 & 0.0199 & 0.0175 & 0.0327 & 0.0179 & 0.0303 & \underline{\textcolor{blue}{0.0147}} & \textbf{\textcolor{red}{0.0119}} \\
 & tOF$\downarrow$ & 0.3000 & 0.2987 & 0.3143 & \underline{\textcolor{blue}{0.2868}} & 0.2880 & 0.3310 & 0.3070 & 0.2971 & 0.3566 & 0.3479 & 0.3323 & 0.4762 & 0.5599 & 0.4725 & 0.9279 & 0.3717 & \textbf{\textcolor{red}{0.2495}} \\
\bottomrule
\end{tabular}%
}
\vspace{-1mm}
\end{table*}

%% file: tabs/table2.tex
\begin{table}[b]
\centering
\caption{Quantitative comparison on additional benchmarks.}
\label{tab:datasets}
\vspace{-2mm}
\scriptsize
\setlength{\tabcolsep}{1.5pt}
\renewcommand{\arraystretch}{0.9}
\setlength{\aboverulesep}{1.2pt}
\setlength{\belowrulesep}{1.6pt}
\resizebox{\columnwidth}{!}{%
\begin{tabular}{ll*{2}{c}@{\hspace{4pt}}c@{\hspace{4pt}}*{3}{c}}
\toprule
& Metric & BF-STVSR$^\dagger$ & V$^3{}^\dagger$
& SeedVR2+RIFE & VEnhancer & OSDEnhancer & \textbf{CanoST} \\
\midrule
\multirow{6}{*}{\rotatebox[origin=c]{90}{\begin{tabular}{@{}c@{}}Adobe240\\$s=4$, $r=4$\end{tabular}}} & PSNR$\uparrow$ & \underline{\textcolor{blue}{26.90}} & \textbf{\textcolor{red}{28.27}} & 24.82 & 21.38 & 25.63 & 26.68 \\
 & SSIM$\uparrow$ & 0.7882 & \textbf{\textcolor{red}{0.8368}} & 0.7479 & 0.6230 & 0.7687 & \underline{\textcolor{blue}{0.7979}} \\
 & LPIPS$\downarrow$ & 0.2622 & 0.2141 & 0.1842 & 0.3375 & \underline{\textcolor{blue}{0.1755}} & \textbf{\textcolor{red}{0.1306}} \\
 & DISTS$\downarrow$ & 0.1440 & 0.1185 & 0.0943 & 0.1532 & \underline{\textcolor{blue}{0.0807}} & \textbf{\textcolor{red}{0.0570}} \\
 & tLPIPS$\downarrow$ & 0.0207 & 0.0209 & \underline{\textcolor{blue}{0.0124}} & 0.0218 & 0.0127 & \textbf{\textcolor{red}{0.0119}} \\
 & tOF$\downarrow$ & 0.9895 & \underline{\textcolor{blue}{0.9474}} & 1.0538 & 1.1427 & 1.1757 & \textbf{\textcolor{red}{0.9470}} \\
\midrule
\multirow{6}{*}{\rotatebox[origin=c]{90}{\begin{tabular}{@{}c@{}}Adobe240\\$s=8$, $r=4$\end{tabular}}} & PSNR$\uparrow$ & \underline{\textcolor{blue}{23.68}} & \textbf{\textcolor{red}{25.10}} & 23.17 & 21.53 & 23.18 & 23.43 \\
 & SSIM$\uparrow$ & \underline{\textcolor{blue}{0.6802}} & \textbf{\textcolor{red}{0.7176}} & 0.6533 & 0.6134 & 0.6528 & 0.6630 \\
 & LPIPS$\downarrow$ & 0.3954 & 0.3969 & \underline{\textcolor{blue}{0.2324}} & 0.4690 & 0.2644 & \textbf{\textcolor{red}{0.1943}} \\
 & DISTS$\downarrow$ & 0.1954 & 0.1877 & \underline{\textcolor{blue}{0.1088}} & 0.2195 & 0.1116 & \textbf{\textcolor{red}{0.0847}} \\
 & tLPIPS$\downarrow$ & 0.0252 & 0.0255 & \underline{\textcolor{blue}{0.0126}} & 0.0305 & 0.0141 & \textbf{\textcolor{red}{0.0123}} \\
 & tOF$\downarrow$ & \underline{\textcolor{blue}{1.0211}} & 1.1544 & 1.0655 & 1.2706 & 1.2132 & \textbf{\textcolor{red}{0.9908}} \\
\midrule
\multirow{6}{*}{\rotatebox[origin=c]{90}{\begin{tabular}{@{}c@{}}YouHQ40\\$s=4$, $r=2$\end{tabular}}} & PSNR$\uparrow$ & 26.46 & \textbf{\textcolor{red}{27.94}} & 24.15 & 21.09 & 25.65 & \underline{\textcolor{blue}{26.97}} \\
 & SSIM$\uparrow$ & 0.7582 & \textbf{\textcolor{red}{0.7966}} & 0.6890 & 0.5896 & 0.7433 & \underline{\textcolor{blue}{0.7684}} \\
 & LPIPS$\downarrow$ & 0.3199 & 0.2888 & 0.2175 & 0.4146 & \underline{\textcolor{blue}{0.1978}} & \textbf{\textcolor{red}{0.1685}} \\
 & DISTS$\downarrow$ & 0.1517 & 0.1406 & 0.1118 & 0.1812 & \underline{\textcolor{blue}{0.0881}} & \textbf{\textcolor{red}{0.0717}} \\
 & tLPIPS$\downarrow$ & 0.0228 & 0.0227 & \underline{\textcolor{blue}{0.0199}} & 0.0379 & 0.0201 & \textbf{\textcolor{red}{0.0168}} \\
 & tOF$\downarrow$ & 0.9185 & \underline{\textcolor{blue}{0.7981}} & 0.8394 & 0.8192 & 0.8802 & \textbf{\textcolor{red}{0.7456}} \\
\midrule
\multirow{6}{*}{\rotatebox[origin=c]{90}{\begin{tabular}{@{}c@{}}UDM10\\$s=4$, $r=2$\end{tabular}}} & PSNR$\uparrow$ & 28.84 & \textbf{\textcolor{red}{29.90}} & 27.56 & 21.98 & 28.19 & \underline{\textcolor{blue}{29.69}} \\
 & SSIM$\uparrow$ & 0.8115 & \underline{\textcolor{blue}{0.8384}} & 0.7788 & 0.6682 & 0.8273 & \textbf{\textcolor{red}{0.8553}} \\
 & LPIPS$\downarrow$ & 0.2629 & 0.2296 & 0.1734 & 0.3647 & \underline{\textcolor{blue}{0.1620}} & \textbf{\textcolor{red}{0.1351}} \\
 & DISTS$\downarrow$ & 0.1631 & 0.1418 & 0.0936 & 0.1831 & \underline{\textcolor{blue}{0.0850}} & \textbf{\textcolor{red}{0.0723}} \\
 & tLPIPS$\downarrow$ & 0.0162 & 0.0185 & 0.0142 & 0.0299 & \underline{\textcolor{blue}{0.0129}} & \textbf{\textcolor{red}{0.0103}} \\
 & tOF$\downarrow$ & 0.6224 & 0.7057 & \underline{\textcolor{blue}{0.4819}} & 0.6381 & 0.7043 & \textbf{\textcolor{red}{0.4191}} \\
\midrule
\multirow{6}{*}{\rotatebox[origin=c]{90}{\begin{tabular}{@{}c@{}}SPMCS\\$s=4$, $r=2$\end{tabular}}} & PSNR$\uparrow$ & 24.92 & \textbf{\textcolor{red}{26.85}} & 24.10 & 19.29 & 24.79 & \underline{\textcolor{blue}{25.96}} \\
 & SSIM$\uparrow$ & 0.7118 & \textbf{\textcolor{red}{0.7706}} & 0.6800 & 0.4991 & 0.7032 & \underline{\textcolor{blue}{0.7399}} \\
 & LPIPS$\downarrow$ & 0.3597 & 0.3152 & \underline{\textcolor{blue}{0.1790}} & 0.4227 & 0.1917 & \textbf{\textcolor{red}{0.1623}} \\
 & DISTS$\downarrow$ & 0.2085 & 0.1825 & 0.1183 & 0.1972 & \underline{\textcolor{blue}{0.1117}} & \textbf{\textcolor{red}{0.0950}} \\
 & tLPIPS$\downarrow$ & 0.0143 & 0.0091 & 0.0094 & 0.0108 & \underline{\textcolor{blue}{0.0060}} & \textbf{\textcolor{red}{0.0059}} \\
 & tOF$\downarrow$ & 0.1084 & \textbf{\textcolor{red}{0.0905}} & 0.1735 & 0.2056 & 0.2160 & \underline{\textcolor{blue}{0.0915}} \\
\bottomrule
\end{tabular}%
}
\end{table}

%% file: tabs/table3.tex
\begin{table}[b]
\centering
\caption{Inference speed (FPS) and peak GPU memory (GiB) on a single NVIDIA B200 GPU for a fixed input of 33 frames at $180\times320$. Memory is the peak over all $r$.}
\vspace{-2mm}
\label{tab:runtime}
\scriptsize
\setlength{\tabcolsep}{1pt}
\renewcommand{\arraystretch}{1.05}
\setlength{\aboverulesep}{1.2pt}
\setlength{\belowrulesep}{1.6pt}
\begin{tabular*}{\columnwidth}{@{\extracolsep{\fill}}l*{8}{c}@{}}
\toprule
& \multicolumn{4}{c}{$s=4$ ($720\times1280$)}
& \multicolumn{4}{c}{$s=8$ ($1440\times2560$)} \\
\cmidrule(lr){2-5} \cmidrule(lr){6-9}
Method
& $r=1$ & $r=4$ & $r=8$ & Mem.
& $r=1$ & $r=4$ & $r=8$ & Mem. \\
\midrule
V$^3$
& 0.38 & 0.87 & 1.11 & \textbf{9.0}
& 0.25 & 0.63 & 0.74 & \textbf{9.1} \\
VEnhancer
& 0.24 & 0.34 & 0.40 & 47.2
& 0.06 & 0.06 & 0.08 & 98.3 \\
OSDEnhancer
& 2.00 & 1.96 & 1.96 & 22.1
& 0.44 & 0.43 & 0.42 & 45.2 \\
SeedVR2+RIFE
& 0.36 & 1.40 & 2.77 & 59.8
& 0.17 & 0.66 & 1.31 & 103.0 \\
CanoST
& \textbf{3.51} & \textbf{4.97} & \textbf{5.49} & 29.6
& \textbf{1.45} & \textbf{1.84} & \textbf{1.90} & 29.6 \\
\bottomrule
\end{tabular*}
\end{table}

%% file: tabs/table4.tex
\begin{table}[b]
\centering
\caption{Cross-request consistency on GoPro, measured by PSNR (dB) between outputs from the same input under different requests at shared timestamps, rather than against GT. Higher-resolution outputs are downsampled to the lower resolution. Temporal-only and spatial-only comparisons fix $s=4$ and $r=1$, respectively.}
\vspace{-2mm}
\label{tab:consistency}
\scriptsize
\setlength{\tabcolsep}{1pt}
\renewcommand{\arraystretch}{1.05}
\setlength{\aboverulesep}{1.2pt}
\setlength{\belowrulesep}{1.6pt}
\begin{tabular*}{\columnwidth}{@{\extracolsep{\fill}}lc*{3}{c}@{}}
\toprule
Requests & Frames & VEnhancer & OSDEnhancer & CanoST \\
\midrule
$r:1\!\leftrightarrow\!8$
& input & 21.39 & 26.33 & \textbf{\textit{identical}} \\
$r:4\!\leftrightarrow\!8$
& intermediate & 21.72 & 27.60 & \textbf{96.80} \\
\midrule
$s:4\!\leftrightarrow\!8$
& input & 19.49 & 26.10 & \textbf{42.82} \\
\midrule
$(s,r):(4,2)\!\leftrightarrow\!(8,8)$
& intermediate & 19.08 & 24.95 & \textbf{39.94} \\
\bottomrule
\end{tabular*}
\end{table}

%% file: tabs/table5.tex
\begin{table}[t]
\centering
\caption{Ablation on GoPro ($r{=}8$). (a) Canonical-state design before adaptation. (b) Canonical-state adaptation using the frozen full renderer from (a).}
\vspace{-2mm}
\label{tab:ablation}
\scriptsize
\setlength{\tabcolsep}{1.5pt}
\renewcommand{\arraystretch}{0.95}
\begin{tabular*}{\columnwidth}{@{\extracolsep{\fill}}cl*{6}{c}@{}}
\toprule
 & & \multicolumn{2}{c}{Input} & \multicolumn{2}{c}{Intermediate} & \multicolumn{2}{c}{Temporal} \\
\cmidrule(lr){3-4} \cmidrule(lr){5-6} \cmidrule(lr){7-8}
$s$ & Variant & LPIPS$\downarrow$ & DISTS$\downarrow$ & LPIPS$\downarrow$ & DISTS$\downarrow$ & tLPIPS$\downarrow$ & tOF$\downarrow$ \\
\midrule
\multicolumn{8}{@{}l}{\textit{(a) Canonical-state design}} \\
\multirow{3}{*}{4} & RGB cascade & 0.1697 & 0.0805 & 0.1804 & 0.0853 & 0.0161 & 0.3594 \\
 & RGB-only renderer & 0.1651 & 0.0792 & 0.1738 & 0.0831 & 0.0133 & 0.2689 \\
 & Full renderer & \textbf{0.1625} & \textbf{0.0785} & \textbf{0.1705} & \textbf{0.0816} & \textbf{0.0114} & \textbf{0.2302} \\
\cmidrule(lr){1-8}
\multirow{3}{*}{8} & RGB cascade & 0.3028 & 0.1544 & 0.3129 & 0.1596 & 0.0204 & 0.4859 \\
 & RGB-only renderer & 0.2684 & 0.1391 & 0.2856 & 0.1531 & 0.0154 & 0.2884 \\
 & Full renderer & \textbf{0.2362} & \textbf{0.1070} & \textbf{0.2413} & \textbf{0.1105} & \textbf{0.0133} & \textbf{0.2586} \\
\midrule
\multicolumn{8}{@{}l}{\textit{(b) Canonical-state adaptation}} \\
\multirow{4}{*}{4} & No adaptation & 0.1625 & 0.0785 & 0.1705 & 0.0816 & 0.0114 & 0.2302 \\
 & Input timestamps only & 0.1602 & 0.0775 & 0.1692 & 0.0806 & 0.0120 & 0.2287 \\
 & w/o $s{>}4$ supervision & 0.1605 & 0.0772 & \textbf{0.1647} & 0.0788 & 0.0124 & 0.2275 \\
 & Full adaptation & \textbf{0.1597} & \textbf{0.0757} & 0.1650 & \textbf{0.0775} & \textbf{0.0107} & \textbf{0.2265} \\
\cmidrule(lr){1-8}
\multirow{4}{*}{8} & No adaptation & 0.2362 & 0.1070 & 0.2413 & 0.1105 & 0.0133 & 0.2586 \\
 & Input timestamps only & 0.2320 & 0.1040 & 0.2397 & 0.1091 & 0.0135 & 0.2558 \\
 & w/o $s{>}4$ supervision & 0.2308 & 0.1071 & 0.2383 & 0.1087 & 0.0133 & 0.2565 \\
 & Full adaptation & \textbf{0.2282} & \textbf{0.1026} & \textbf{0.2344} & \textbf{0.1045} & \textbf{0.0119} & \textbf{0.2495} \\
\bottomrule
\end{tabular*}
\vspace{-2mm}
\end{table}

%% file: sec/5_conclusion.tex
\section{Conclusion}
\label{sec:conclusion}

We presented CanoST, a generative C-STVSR framework that separates request-independent generation from continuous space-time rendering: a canonical state is generated once per input video and rendered at arbitrary spatial resolutions and timestamps. Canonical-state adaptation trains the generator through a frozen renderer, shaping the state with supervision at intermediate timestamps and larger spatial upscaling factors. Across five benchmarks, CanoST achieves the lowest LPIPS, DISTS, and tLPIPS among the compared methods in every evaluated setting, reducing LPIPS by 11.9\%--24.9\% relative to the best competing result in each GoPro setting. It also improves cross-request consistency over the evaluated generative C-STVSR methods and achieves a $1.8$--$4.5\times$ speedup over the fastest baseline in this group. Ablations confirm the benefits of retaining decoder features and adapting the state through rendered-output supervision under the same generation budget. These results demonstrate that a single generation at input timestamps and a fixed reference resolution can support high-quality continuous space-time restoration without generating at the target resolution and frame rate of each request.

%% file: sec/X_suppl.tex
\clearpage
\appendix

\setcounter{table}{0}
\setcounter{figure}{0}
\setcounter{equation}{0}

\renewcommand{\thetable}{S\arabic{table}}
\renewcommand{\thefigure}{S\arabic{figure}}
\renewcommand{\theequation}{S\arabic{equation}}

\ifdefined\hypersetup
    \renewcommand{\theHtable}{supp.\arabic{table}}
    \renewcommand{\theHfigure}{supp.\arabic{figure}}
    \renewcommand{\theHequation}{supp.\arabic{equation}}
\fi

\maketitlesupplementary

% Allow dedicated supplementary float pages without delaying the float queue.
\renewcommand{\floatpagefraction}{0.6}
\renewcommand{\dblfloatpagefraction}{0.6}

\section{Training Details}
\label{sec:supp_training}

We use VGG-based LPIPS~\cite{zhang2018unreasonable} for training and AlexNet-based LPIPS for evaluation. The generator uses an empty text prompt. We use $128\times128$ LR crops for generative restoration and $128\times128$, $88\times88$, or $64\times64$ LR crops for renderer training and canonical-state adaptation. In the latter two stages, we randomly sample target output resolutions, covering both integer and non-integer spatial scale factors within $[1,8]$, subject to the available GT resolution.

\paragraph{Generative restoration.}
Let $\mathbf{Y}_{\mathrm{in}}$ denote GT frames at the input timestamps and reference resolution, and let $z_{\mathbf{Y}}=\mathcal{E}(\mathbf{Y}_{\mathrm{in}})$. We sample $\xi\sim\mathcal{U}(0,1)$, set $\sigma=3\xi/(1+2\xi)$, and interpolate $z_\sigma=(1-\sigma)z_{\mathbf{Y}}+\sigma z_{\mathrm{LR}}$. The training objective is defined as:
\begin{equation}
\begin{aligned}
\mathcal{L}_{\mathrm{FM}} &=\mathbb{E}_{\xi}\big\| v_\theta(z_\sigma,\sigma,z_{\mathrm{LR}}) -(z_{\mathrm{LR}}-z_{\mathbf{Y}}) \big\|_2^2,\\
\mathcal{L}_{\mathrm{rest}} &=\mathcal{L}_{\mathrm{FM}} +\lambda_{\mathrm{roll}}(k) \big(0.5\mathcal{L}_1 +0.5\mathcal{L}_{\mathrm{DISTS}} +0.1\mathcal{L}_{\mathrm{LPIPS}}\big),
\end{aligned}
\label{eq:supp_rest}
\end{equation}
where $v_\theta$ is the transformer-predicted velocity, the image losses compare $\bar{\mathbf{Y}}$ with $\mathbf{Y}_{\mathrm{in}}$, and $\lambda_{\mathrm{roll}}(k)=\min(1,k/1000)$ for training iteration $k$. The four-step Euler sampler uses $\sigma$ levels $(1,0.9,0.75,0.5,0)$. Image-loss gradients propagate through the sampler and frozen VAE decoder.

\paragraph{Renderer training.}
For input and intermediate timestamps, $\mathcal{T}_{\mathrm{in}}$ and $\mathcal{T}_{\mathrm{mid}}$, we define the reconstruction loss as:
\begin{equation}
\begin{aligned}
\mathcal{L}_{\mathrm{rec}} &=\sum_{\mathcal{T}\in \{\mathcal{T}_{\mathrm{in}},\mathcal{T}_{\mathrm{mid}}\}} \big[\mathcal{L}_1+0.5\mathcal{L}_{\mathrm{LPIPS}}\big]_{\mathcal{T}}\\
&\quad+0.5\mathcal{L}_{\mathrm{DISTS}}.
\end{aligned}
\label{eq:supp_render}
\end{equation}
We additionally supervise intermediate flows using RAFT~\cite{teed2020raft} estimates from GT frames and frozen RIFE~\cite{huang2022rife} estimates from restored input frames. Auxiliary visibility and motion-boundary losses are also applied.

\paragraph{Adversarial fine-tuning.}
We further fine-tune the renderer using a 3D PatchGAN~\cite{isola2017image} discriminator with hinge adversarial loss~\cite{lim2017geometric} and discriminator feature matching~\cite{wang2018high}. The discriminator processes contiguous video segments spanning two adjacent input timestamps and all intermediate timestamps between them.

\paragraph{Canonical-state adaptation.}
For $\ell$ in Eq.~(\ref{eq:canonical_adaptation}), we use $\mathcal{L}_{\mathrm{rec}}$ together with the adversarial and feature-matching losses, omitting the auxiliary flow, visibility, and motion-boundary losses. The renderer remains frozen, while the discriminator continues training. We set $\lambda_{\mathrm{rest}}=1$ and apply the restoration loss only to samples with $128\times128$ LR inputs.

\input{tabs/table_s8}
\input{tabs/table_s4}
\input{tabs/table_s6}

\vspace{-2mm}
\section{Generality across Generative Backbones}
\vspace{-2mm}

CanoST deliberately builds on an established generative backbone and rendering components. Its central design choice is to generate a request-independent canonical state at the input timestamps and render outputs at arbitrary spatial resolutions and timestamps from this state. We investigate whether this separation of generation and rendering extends across different generative backbones. 

We apply our renderer $\mathcal{R}_\phi$ to FlashVSR~\cite{zhuang2026flashvsr}, DOVE~\cite{chen2025dove}, and SeedVR2~\cite{wang2026seedvr2}, which use Wan~\cite{wan2025wan}, CogVideoX~\cite{yang2025cogvideox}, and Swin-MMDiT~\cite{wang2025seedvr} backbones, respectively. For each model, we construct a canonical state at $\times4$ the LR resolution and fine-tune only CanoST's trained renderer for 1k steps, with newly initialized generator-specific input projections. We deliberately omit canonical-state adaptation and freeze the generator, keeping its weights identical to those used in the corresponding cascades. Updating the generator would introduce another source of improvement and prevent us from isolating the contribution of rendering. This experiment therefore evaluates transfer across backbones rather than the performance of fully adapted generator--renderer pairs.

Table~\ref{tab:supp_generality} shows consistent improvements across all three generators. At the same generation resolution, our renderer improves all six metrics over the corresponding cascades for every generator and setting, namely the RIFE cascades at $s=4$ and restore-then-upsample at $s=8$. At $s=4$, our renderer reduces tOF by 22--42\%. Compared with upsample-then-restore, which generates at the target resolution, our renderer achieves lower LPIPS and DISTS for both DOVE and SeedVR2 at both temporal scales while generating only one quarter as many pixels per frame. For SeedVR2 at $(s,r)=(8,8)$, it improves all six metrics.

These results show that canonical-state rendering transfers across distinct generator backbones, even without canonical-state adaptation. With only 1k steps of renderer fine-tuning, a frozen fixed-scale generator can serve arbitrary space-time requests and outperform its own cascades at the same generation resolution. Higher perceptual quality therefore need not require generation at the target resolution.

\section{Additional Analysis}

\subsection{Runtime Analysis}

Table~\ref{tab:supp_runtime} reports generation and rendering times for a fixed input under different output requests $(s,r)$. Generation takes 4.84\,s across all tested requests, since the canonical state is constructed at a fixed reference resolution and at the input timestamps. This state and its request-independent features can be reused across requests from the same input. Rendering time increases with output resolution and frame count, as the local implicit residual decoder $\mathcal{I}$ is queried at every output coordinate. Consequently, rendering accounts for most of the runtime at larger spatial and temporal scales.

\subsection{Reference Resolution}

Table~\ref{tab:supp_cano_scale} compares separately trained variants with different reference resolutions, set by $\times1$, $\times2$, or $\times4$ input upsampling before VAE encoding. VAE encoding and transformer patchification jointly reduce each spatial dimension by a factor of 16, so smaller upsampling factors leave fewer spatial tokens for generation. The default $\times4$ setting achieves the best results across all quality metrics at both output scales, improving restoration at input and intermediate timestamps as well as temporal consistency.

Smaller upsampling factors improve end-to-end FPS, but the gains are modest at $s=8$, consistent with the dominant rendering cost shown in Table~\ref{tab:supp_runtime}. At this scale, reducing input upsampling from $\times4$ to $\times2$ increases FPS from 1.90 to 2.06, while intermediate-frame LPIPS worsens from 0.2344 to 0.3104. These results support our default $\times4$ setting for high-quality space-time restoration.

\input{tabs/table_s9}

\newpage
\subsection{Adaptation Target}

Table~\ref{tab:supp_adaptation_target} examines whether further renderer training can achieve the same improvements as canonical-state adaptation. Starting from the same pre-adaptation model, we perform 2K additional training steps by updating either the renderer or the generator while keeping the other fixed. Both variants use the same rendered-output supervision, output-request sampling distribution, and learning-rate schedule.

Renderer-only training slightly improves LPIPS and DISTS at $s=4$, but does not improve the temporal metrics and worsens all six metrics at $s=8$. Generator-only training, \textit{i.e.,} canonical-state adaptation, achieves the lowest values for all six metrics at both scales among the three variants. These results show that, under this training schedule, adapting the generated canonical state is more effective than further training the renderer for improving restoration quality and temporal consistency.

\section{Additional Quantitative Results}
\label{sec:supp_quantitative}

\input{tabs/table_s1}

\subsection{Performance across Spatial Scales}

Table~\ref{tab:supp_scale} reports full quantitative results on GoPro across spatial upscaling factors from $2$ to $12$ at $r=4$ and $r=8$. The GT output resolution is fixed, while the LR input resolution varies with $s$. CanoST achieves the lowest LPIPS, DISTS, tLPIPS, and tOF in every setting. It also achieves the highest PSNR and SSIM among the compared generative methods in most settings. These advantages extend to non-integer scales ($s=2.5$ and $3.5$) and to $s=12$, beyond the training range.

\clearpage
\input{tabs/table_s2}
\input{tabs/table_s3}
\input{tabs/table_s5}

\subsection{Performance across Temporal Scales}

Table~\ref{tab:supp_rsweep} reports full quantitative results on GoPro across temporal upscaling factors from $2$ to $16$ at $s=4$. The GT frame rate is fixed, while input frames are temporally subsampled by a factor of $r$. CanoST achieves the lowest LPIPS, DISTS, and tLPIPS at every $r$, and the lowest tOF except at $r=2$. It also achieves the highest PSNR and SSIM among the compared generative methods at every $r$. These improvements hold at $r=3$ and $6$, which are not used in training, and persist at $r=12$ and $16$, beyond the training range, showing that CanoST maintains its advantage when reconstructing intermediate frames from sparser temporal observations.

\newpage
\subsection{\texorpdfstring{$\times4$}{×4} Spatial Restoration}

Table~\ref{tab:supp_r1} compares CanoST with other C-STVSR methods and dedicated generative VSR models at $s=4$ and $r=1$ on GoPro, UDM10, SPMCS, and YouHQ40. Although CanoST is designed for arbitrary-scale C-STVSR, it achieves the lowest LPIPS and DISTS across all four datasets in this fixed-scale spatial restoration setting. On every dataset, it also achieves the highest PSNR and SSIM among the compared generative methods and ranks first or second in tLPIPS and tOF among all compared methods. These results show that CanoST, while supporting arbitrary space-time scales, outperforms dedicated generative VSR models in both perceptual quality and reconstruction fidelity even in their standard $\times4$ VSR setting.

\subsection{Real-World Restoration}
\label{sec:supp_real}

Table~\ref{tab:supp_real} compares methods on three real-world datasets, RealVSR~\cite{yang2021real}, MVSR4x~\cite{wang2023benchmark}, and VideoLQ~\cite{chan2022realbasicvsr}, at $s=4$ with $r\in\{1,2\}$. For space-time restoration at $r=2$, CanoST achieves the lowest LPIPS, DISTS, and tLPIPS on both RealVSR and MVSR4x, together with the lowest tOF on MVSR4x and the second-lowest tOF on RealVSR. For spatial-only restoration at $r=1$, it achieves the lowest LPIPS on RealVSR and the highest PSNR among the compared generative methods on MVSR4x. These results show that the advantages of CanoST in perceptual quality and temporal consistency carry over to real-world degradations.

On VideoLQ, which has no GT, we evaluate restoration quality using MUSIQ~\cite{ke2021musiq} and CLIP-IQA~\cite{wang2023exploring}. CanoST achieves competitive results, ranking second in both metrics among the compared methods at $r=2$. However, as discussed in~\cite{wang2026seedvr2}, these metrics can favor sharpness without fully reflecting the quality of restored details.

\clearpage
\input{tabs/table_s7}

\subsection{Comparison with Generative VFI}

The cascades in the main paper combine generative VSR with regression-based VFI. We extend this comparison to generative VFI by combining SeedVR2~\cite{wang2026seedvr2} with LDF-VFI~\cite{peng2026ldfvfi}. Table~\ref{tab:supp_ldfvfi} compares this combination with the existing cascades and CanoST on GoPro at $s=4$ and $r\in\{4,8\}$. The cascade with LDF-VFI achieves the lowest LPIPS among the evaluated cascades at both temporal scales. CanoST achieves the best results across all six metrics in both settings, maintaining its advantage when the cascade uses generative models for both spatial restoration and frame interpolation.

\section{Additional Qualitative Results}
\begin{figure*}[p]
    \centering
    \includegraphics[width=0.95\textwidth]{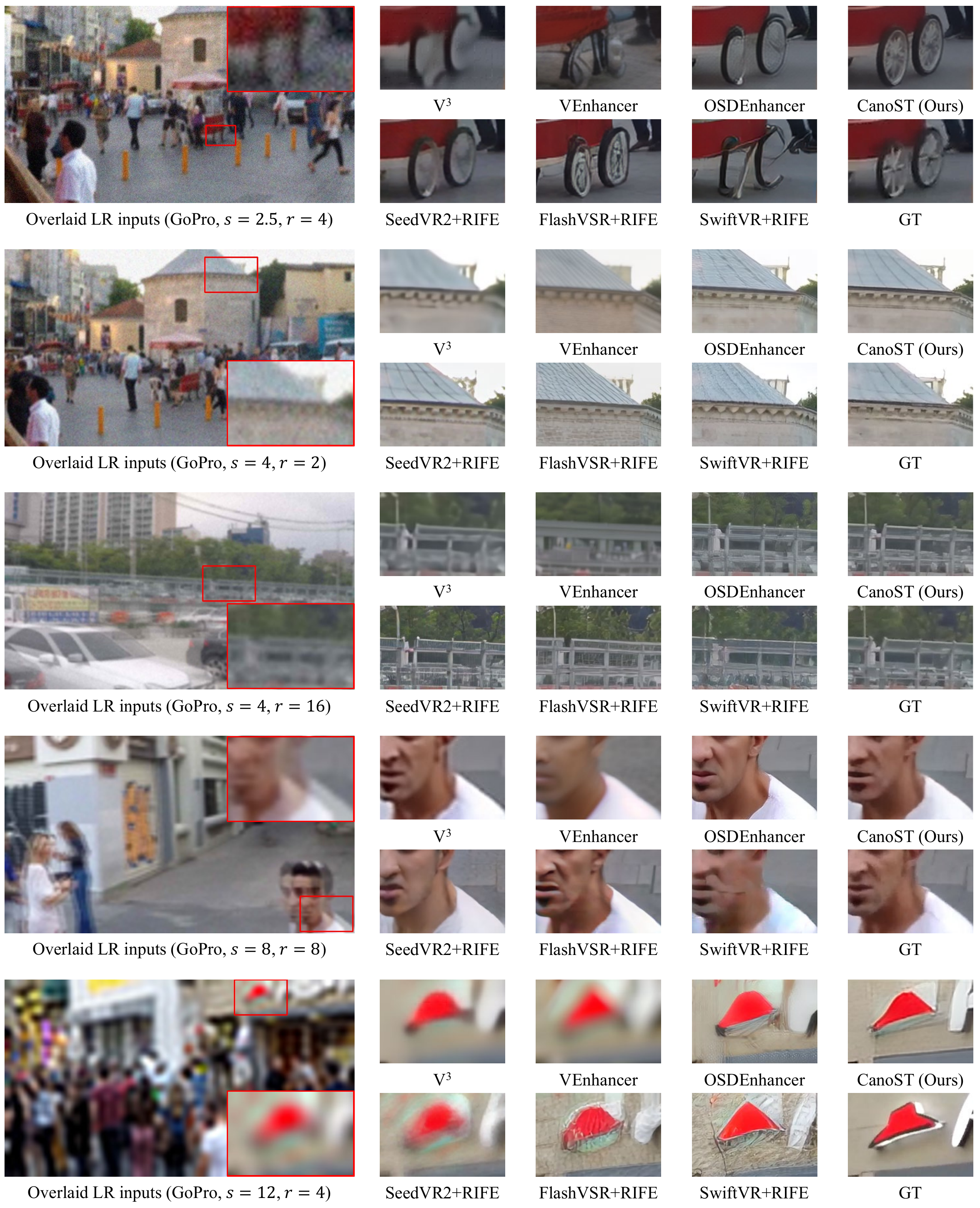}
    \caption{\textbf{Qualitative comparison on GoPro~\cite{nah2017deep}.} Examples cover different spatial and temporal scales, including a non-integer scale ($s=2.5$) and scales beyond the training range ($s=12$ and $r=16$).}
    \label{fig:supp_qual1}
\end{figure*}

\begin{figure*}[p]
    \centering
    \includegraphics[width=0.95\textwidth]{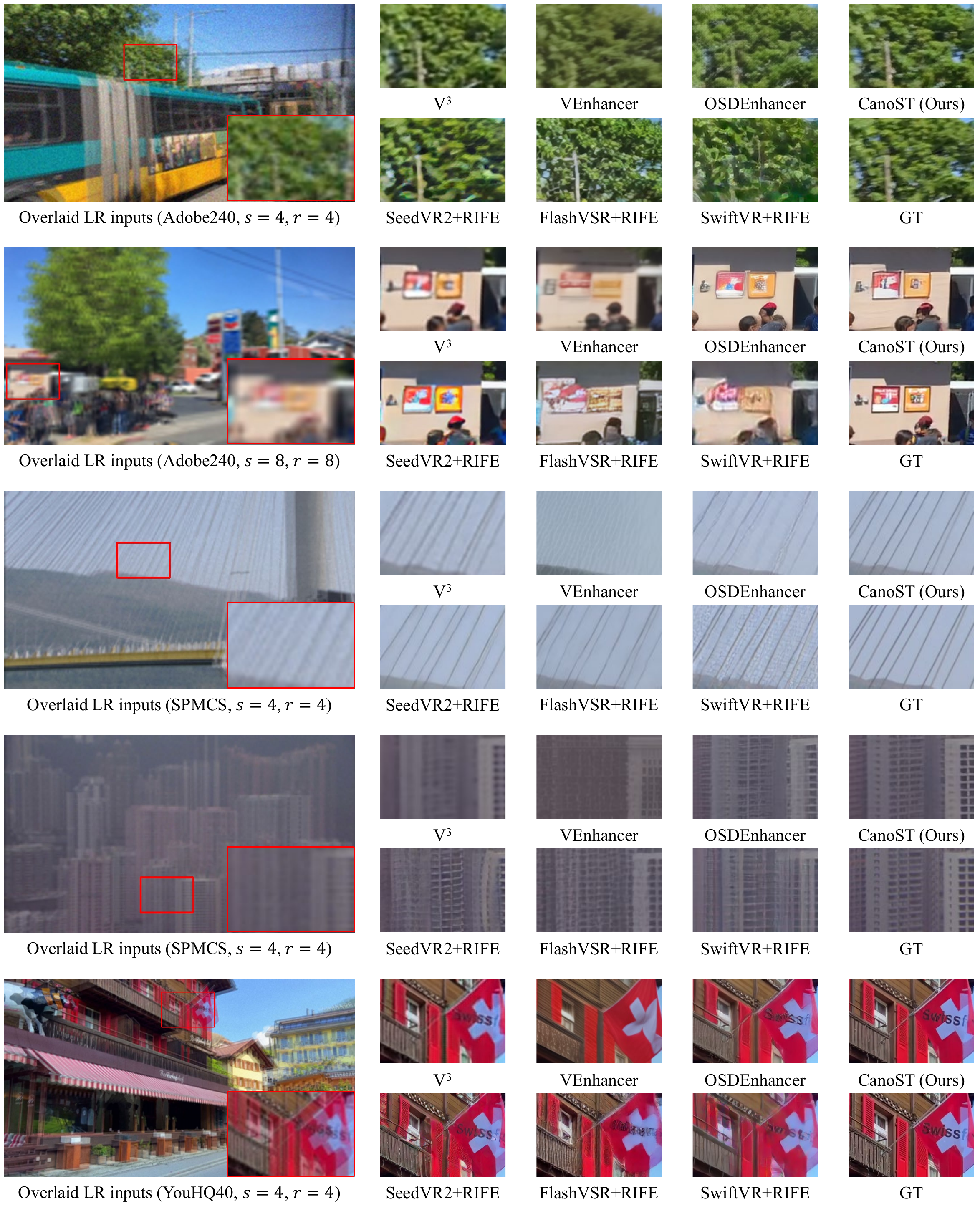}
    \caption{\textbf{Qualitative comparison on Adobe240~\cite{su2017adobe}, SPMCS~\cite{tao2017detail}, and YouHQ40~\cite{zhou2024upscaleavideo} with synthetic degradations.}}
    \label{fig:supp_qual2}
\end{figure*}

\begin{figure*}[p]
    \centering
    \includegraphics[width=0.95\textwidth]{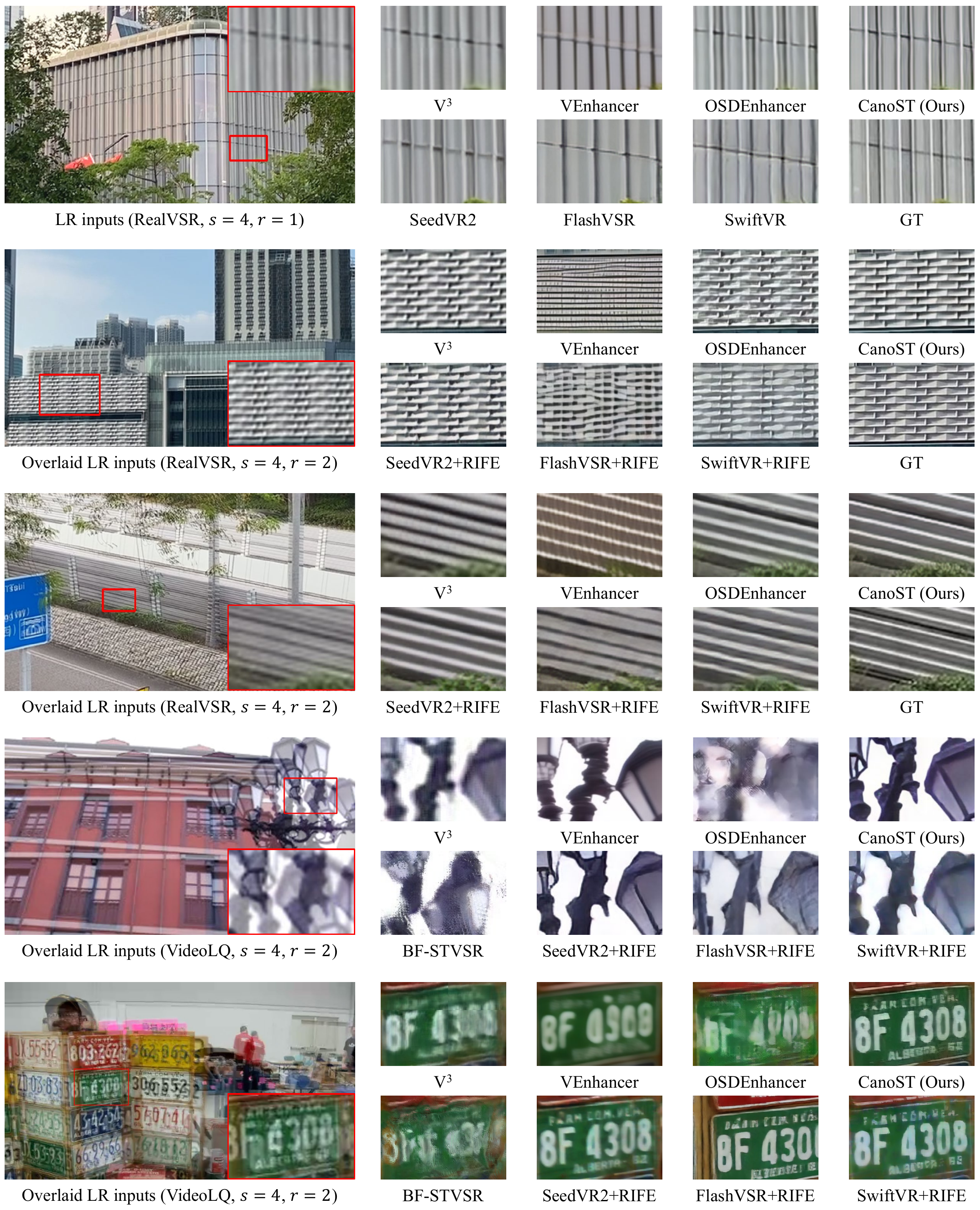}
    \caption{\textbf{Qualitative comparison on real-world videos from RealVSR~\cite{yang2021real} and VideoLQ~\cite{chan2022realbasicvsr}.} GT is not available for VideoLQ.}
    \label{fig:supp_qual3}
\end{figure*}

Figs.~\ref{fig:supp_qual1}--\ref{fig:supp_qual3} provide additional qualitative comparisons under synthetic and real-world degradations, including spatial and temporal scales beyond the training range. CanoST recovers fine details while preserving scene structure, with fewer visible distortions and unwanted textures than the competing methods. 

\newpage
\section{Limitations}
Although CanoST demonstrates that generation can be decoupled from output resolution and frame rate, its current implementation incurs substantial rendering cost for high-resolution, high-frame-rate outputs. The local implicit residual decoder $\mathcal{I}$ is queried at every output coordinate, making rendering the dominant cost at large spatial and temporal scales (Table~\ref{tab:supp_runtime}). Thus, sharing generation across requests reduces generation cost, but efficient continuous decoding remains necessary to improve overall throughput.

This separation also shifts spatial upsampling beyond the reference resolution to the renderer. CanoST constructs its canonical state at a fixed $\times4$ reference resolution, so the renderer must perform greater spatial upsampling as $s$ increases beyond $4$. In Table~\ref{tab:supp_scale}, the relative LPIPS and DISTS reductions over the best competing results decrease from 23.1--24.9\% and 25.0--27.6\% at $s=4$ to 11.9--14.5\% and 15.9--20.2\% at $s=8$, respectively. Table~\ref{tab:supp_cano_scale} shows that increasing the reference resolution from $\times1$ to $\times4$ improves restoration at both $s=4$ and $s=8$, at the cost of lower end-to-end FPS. Evaluating this trade-off beyond the default $\times4$ reference resolution is left for future work.

\clearpage
\renewcommand{\floatpagefraction}{0.99}
\renewcommand{\dblfloatpagefraction}{0.99}

%% file: tabs/table_s8.tex
\begin{table*}[p]
\centering
\caption{Applying the renderer $\mathcal{R}_\phi$ of CanoST to other generators on GoPro. +Our renderer uses a canonical state generated at $\times4$ the LR resolution. Each generator is frozen, and only the renderer is fine-tuned for 1k steps to isolate the effect of rendering. At $s=8$, pre (\textit{upsample-then-restore}) and post (\textit{restore-then-upsample}) apply $\times2$ bicubic upsampling before and after generation, respectively. Generated pixels are counted per frame relative to $\times4$ generation for the same LR input. Best results within each generator and setting are in \textbf{bold}.}
\label{tab:supp_generality}
\small
\setlength{\tabcolsep}{4pt}
\renewcommand{\arraystretch}{0.92}
\begin{tabular*}{\textwidth}{@{\extracolsep{\fill}}llc*{6}{c}@{}}
\toprule
Scale & Method & \shortstack{Generated pixels\\(rel.)} & PSNR$\uparrow$ & SSIM$\uparrow$ & LPIPS$\downarrow$ & DISTS$\downarrow$ & tLPIPS$\downarrow$ & tOF$\downarrow$ \\
\midrule
\multirow{6}{*}{\rotatebox[origin=c]{90}{$s=4$, $r=4$}} & FlashVSR+RIFE & $1\times$ & 22.42 & 0.6109 & 0.2814 & 0.1332 & 0.0120 & 0.2716 \\
 & FlashVSR+Our renderer & $1\times$ & \textbf{23.53} & \textbf{0.6728} & \textbf{0.2307} & \textbf{0.1116} & \textbf{0.0105} & \textbf{0.2051} \\
\cmidrule(lr){2-9}
 & DOVE+RIFE & $1\times$ & 25.74 & 0.7608 & 0.2262 & 0.1193 & 0.0094 & 0.2477 \\
 & DOVE+Our renderer & $1\times$ & \textbf{25.81} & \textbf{0.7643} & \textbf{0.2174} & \textbf{0.1096} & \textbf{0.0086} & \textbf{0.1441} \\
\cmidrule(lr){2-9}
 & SeedVR2+RIFE & $1\times$ & 25.76 & 0.7734 & 0.2018 & 0.1092 & 0.0093 & 0.2085 \\
 & SeedVR2+Our renderer & $1\times$ & \textbf{26.33} & \textbf{0.7844} & \textbf{0.1760} & \textbf{0.0948} & \textbf{0.0086} & \textbf{0.1500} \\
\midrule
\multirow{6}{*}{\rotatebox[origin=c]{90}{$s=4$, $r=8$}} & FlashVSR+RIFE & $1\times$ & 21.64 & 0.5905 & 0.2849 & 0.1257 & 0.0122 & 0.3580 \\
 & FlashVSR+Our renderer & $1\times$ & \textbf{22.42} & \textbf{0.6370} & \textbf{0.2521} & \textbf{0.1145} & \textbf{0.0109} & \textbf{0.2785} \\
\cmidrule(lr){2-9}
 & DOVE+RIFE & $1\times$ & 24.92 & 0.7448 & 0.2377 & 0.1259 & 0.0154 & 0.3207 \\
 & DOVE+Our renderer & $1\times$ & \textbf{25.10} & \textbf{0.7450} & \textbf{0.2301} & \textbf{0.1192} & \textbf{0.0131} & \textbf{0.2353} \\
\cmidrule(lr){2-9}
 & SeedVR2+RIFE & $1\times$ & 24.18 & 0.7270 & 0.2137 & 0.1082 & 0.0192 & 0.3089 \\
 & SeedVR2+Our renderer & $1\times$ & \textbf{25.07} & \textbf{0.7507} & \textbf{0.1905} & \textbf{0.0958} & \textbf{0.0135} & \textbf{0.2336} \\
\midrule
\multirow{9}{*}{\rotatebox[origin=c]{90}{$s=8$, $r=1$}} & FlashVSR (pre) & $4\times$ & \textbf{21.21} & \textbf{0.5562} & \textbf{0.3119} & 0.1364 & \textbf{0.0222} & \textbf{1.3649} \\
 & FlashVSR (post) & $1\times$ & 20.15 & 0.5215 & 0.3491 & 0.1542 & 0.0254 & 2.1698 \\
 & FlashVSR+Our renderer & $1\times$ & 21.01 & 0.5539 & 0.3167 & \textbf{0.1360} & 0.0226 & 1.5947 \\
\cmidrule(lr){2-9}
 & DOVE (pre) & $4\times$ & \textbf{23.79} & \textbf{0.6862} & 0.3293 & 0.1683 & 0.0185 & \textbf{0.8015} \\
 & DOVE (post) & $1\times$ & 23.50 & 0.6721 & 0.3398 & 0.1810 & 0.0198 & 0.9656 \\
 & DOVE+Our renderer & $1\times$ & 23.56 & 0.6735 & \textbf{0.3224} & \textbf{0.1573} & \textbf{0.0155} & 0.8058 \\
\cmidrule(lr){2-9}
 & SeedVR2 (pre) & $4\times$ & 23.27 & 0.6608 & 0.2676 & 0.1256 & 0.0290 & \textbf{0.5004} \\
 & SeedVR2 (post) & $1\times$ & 22.94 & 0.6539 & 0.3181 & 0.1504 & 0.0308 & 1.2466 \\
 & SeedVR2+Our renderer & $1\times$ & \textbf{23.28} & \textbf{0.6669} & \textbf{0.2660} & \textbf{0.1239} & \textbf{0.0218} & 0.5340 \\
\midrule
\multirow{9}{*}{\rotatebox[origin=c]{90}{$s=8$, $r=8$}} & FlashVSR (pre)+RIFE & $4\times$ & \textbf{21.28} & \textbf{0.5658} & \textbf{0.3072} & 0.1324 & \textbf{0.0185} & 0.3566 \\
 & FlashVSR (post)+RIFE & $1\times$ & 20.28 & 0.5320 & 0.3501 & 0.1518 & 0.0229 & 0.4805 \\
 & FlashVSR+Our renderer & $1\times$ & 21.02 & 0.5597 & 0.3124 & \textbf{0.1312} & 0.0186 & \textbf{0.3298} \\
\cmidrule(lr){2-9}
 & DOVE (pre)+RIFE & $4\times$ & \textbf{23.49} & \textbf{0.6818} & 0.3284 & 0.1678 & 0.0172 & 0.3310 \\
 & DOVE (post)+RIFE & $1\times$ & 23.26 & 0.6690 & 0.3424 & 0.1849 & 0.0225 & 0.3635 \\
 & DOVE+Our renderer & $1\times$ & 23.37 & 0.6766 & \textbf{0.3240} & \textbf{0.1561} & \textbf{0.0168} & \textbf{0.2558} \\
\cmidrule(lr){2-9}
 & SeedVR2 (pre)+RIFE & $4\times$ & 22.91 & 0.6540 & 0.2653 & 0.1240 & 0.0174 & 0.3143 \\
 & SeedVR2 (post)+RIFE & $1\times$ & 22.58 & 0.6322 & 0.3254 & 0.1511 & 0.0211 & 0.3482 \\
 & SeedVR2+Our renderer & $1\times$ & \textbf{23.11} & \textbf{0.6624} & \textbf{0.2624} & \textbf{0.1228} & \textbf{0.0172} & \textbf{0.2744} \\
\bottomrule
\end{tabular*}
\end{table*}

%% file: tabs/table_s4.tex
\begin{table*}[p]
\centering
\caption{Runtime breakdown of CanoST on a single NVIDIA B200 GPU for 33 input frames at $180\times320$. Generation includes canonical-state construction and request-independent feature processing.}
\label{tab:supp_runtime}
\small
\begin{tabular*}{\textwidth}{@{\extracolsep{\fill}}cc c ccc c@{}}
\toprule
$s$ & $r$ & Output frames & Generation time (s) & Rendering time (s) & Total time (s) & FPS \\
\midrule
\multirow{4}{*}{4} & 1 & 33 & 4.84 & 4.55 & 9.39 & 3.51 \\
 & 2 & 65 & 4.84 & 9.86 & 14.70 & 4.42 \\
 & 4 & 129 & 4.84 & 21.10 & 25.94 & 4.97 \\
 & 8 & 257 & 4.84 & 41.94 & 46.78 & 5.49 \\
\midrule
\multirow{4}{*}{8} & 1 & 33 & 4.84 & 17.97 & 22.81 & 1.45 \\
 & 2 & 65 & 4.84 & 34.23 & 39.07 & 1.66 \\
 & 4 & 129 & 4.84 & 65.32 & 70.16 & 1.84 \\
 & 8 & 257 & 4.84 & 130.73 & 135.57 & 1.90 \\
\bottomrule
\end{tabular*}
\end{table*}

%% file: tabs/table_s6.tex
\begin{table*}[!t]
\centering
\caption{Ablation on input upsampling before VAE encoding on GoPro ($r=8$). Each variant is trained separately. FPS includes generation and rendering under the timing setup of Table~\ref{tab:supp_runtime}.}
\label{tab:supp_cano_scale}
\scriptsize
\setlength{\tabcolsep}{2.5pt}
\renewcommand{\arraystretch}{1.05}
\begin{tabular*}{\textwidth}{@{\extracolsep{\fill}}cc*{11}{c}@{}}
\toprule
\multirow{2}{*}{$s$} & \multirow{2}{*}{\shortstack{Input\\upsampling}} & \multicolumn{4}{c}{Input} & \multicolumn{4}{c}{Intermediate} & \multicolumn{2}{c}{Temporal} & \multirow{2}{*}{FPS$\uparrow$} \\
\cmidrule(lr){3-6} \cmidrule(lr){7-10} \cmidrule(lr){11-12}
 & & PSNR$\uparrow$ & SSIM$\uparrow$ & LPIPS$\downarrow$ & DISTS$\downarrow$ & PSNR$\uparrow$ & SSIM$\uparrow$ & LPIPS$\downarrow$ & DISTS$\downarrow$ & tLPIPS$\downarrow$ & tOF$\downarrow$ & \\
\midrule
\multirow{3}{*}{4} & $\times1$ & 19.83 & 0.4683 & 0.3903 & 0.2330 & 19.46 & 0.4672 & 0.4100 & 0.2318 & 0.0295 & 0.4026 & \textbf{7.09} \\
 & $\times2$ & 24.95 & 0.7125 & 0.1956 & 0.0991 & 24.31 & 0.6955 & 0.2039 & 0.1005 & 0.0151 & 0.2551 & 6.75 \\
 & $\times4$ (default) & \textbf{26.44} & \textbf{0.7765} & \textbf{0.1597} & \textbf{0.0757} & \textbf{25.37} & \textbf{0.7534} & \textbf{0.1650} & \textbf{0.0775} & \textbf{0.0107} & \textbf{0.2265} & 5.49 \\
\midrule
\multirow{3}{*}{8} & $\times1$ & 18.28 & 0.3806 & 0.4451 & 0.2505 & 17.89 & 0.3735 & 0.4737 & 0.2649 & 0.0380 & 0.6156 & \textbf{2.11} \\
 & $\times2$ & 21.88 & 0.5763 & 0.2915 & 0.1828 & 21.37 & 0.5677 & 0.3104 & 0.1875 & 0.0242 & 0.3624 & 2.06 \\
 & $\times4$ (default) & \textbf{23.97} & \textbf{0.6921} & \textbf{0.2282} & \textbf{0.1026} & \textbf{23.40} & \textbf{0.6752} & \textbf{0.2344} & \textbf{0.1045} & \textbf{0.0119} & \textbf{0.2495} & 1.90 \\
\bottomrule
\end{tabular*}
\end{table*}

%% file: tabs/table_s9.tex
\begin{table}[t]
\centering
\caption{Effect of the adaptation target on GoPro ($r=8$). Generator-only corresponds to Full adaptation (\textit{i.e.,} canonical-state adaptation) in Table~\ref{tab:ablation}(b) of the main paper.}
\label{tab:supp_adaptation_target}
\scriptsize
\setlength{\tabcolsep}{1.5pt}
\renewcommand{\arraystretch}{0.95}
\begin{tabular*}{\columnwidth}{@{\extracolsep{\fill}}cl*{6}{c}@{}}
\toprule
 & & \multicolumn{2}{c}{Input} & \multicolumn{2}{c}{Intermediate} & \multicolumn{2}{c}{Temporal} \\
\cmidrule(lr){3-4} \cmidrule(lr){5-6} \cmidrule(lr){7-8}
$s$ & Variant & LPIPS$\downarrow$ & DISTS$\downarrow$ & LPIPS$\downarrow$ & DISTS$\downarrow$ & tLPIPS$\downarrow$ & tOF$\downarrow$ \\
\midrule
\multirow{3}{*}{4} & No adaptation & 0.1625 & 0.0785 & 0.1705 & 0.0816 & 0.0114 & 0.2302 \\
 & Renderer-only & 0.1619 & 0.0781 & 0.1700 & 0.0815 & 0.0114 & 0.2325 \\
 & Generator-only (ours) & \textbf{0.1597} & \textbf{0.0757} & \textbf{0.1650} & \textbf{0.0775} & \textbf{0.0107} & \textbf{0.2265} \\
\midrule
\multirow{3}{*}{8} & No adaptation & 0.2362 & 0.1070 & 0.2413 & 0.1105 & 0.0133 & 0.2586 \\
 & Renderer-only & 0.2370 & 0.1072 & 0.2419 & 0.1115 & 0.0140 & 0.2651 \\
 & Generator-only (ours) & \textbf{0.2282} & \textbf{0.1026} & \textbf{0.2344} & \textbf{0.1045} & \textbf{0.0119} & \textbf{0.2495} \\
\bottomrule
\end{tabular*}
\end{table}

%% file: tabs/table_s1.tex
\begin{table*}[p]
\centering
\caption{Full quantitative comparison on GoPro~\cite{nah2017deep} across spatial scales $s$ at $r=4$ and $r=8$. $^\dagger$ denotes models retrained using the RealBasicVSR~\cite{chan2022realbasicvsr} degradation pipeline. Best and second-best results are highlighted in \textbf{\textcolor{red}{red}} and \underline{\textcolor{blue}{blue}}, respectively.}\label{tab:supp_scale}
\scriptsize
\setlength{\tabcolsep}{2.5pt}
\renewcommand{\arraystretch}{0.92}
\resizebox{\textwidth}{!}{%
\begin{tabular}{l|l|*{5}{c}|*{5}{c}}
\toprule
\multirow{3}{*}{Scale} & \multirow{3}{*}{Metric} & \multicolumn{5}{c|}{$r=4$} & \multicolumn{5}{c}{$r=8$} \\
 & & \multicolumn{5}{c}{\hrulefill} & \multicolumn{5}{c}{\hrulefill} \\
 & & BF-STVSR$^\dagger$ & V$^3{}^\dagger$ & SeedVR2+RIFE & OSDEnhancer & \textbf{CanoST} & BF-STVSR$^\dagger$ & V$^3{}^\dagger$ & SeedVR2+RIFE & OSDEnhancer & \textbf{CanoST} \\
\midrule
\multirow{6}{*}{$s=2$} & PSNR$\uparrow$ & 26.90 & \textbf{\textcolor{red}{29.12}} & 26.46 & 26.28 & \underline{\textcolor{blue}{27.07}} & 25.68 & \textbf{\textcolor{red}{27.92}} & 24.92 & 25.30 & \underline{\textcolor{blue}{25.88}} \\
 & SSIM$\uparrow$ & 0.7869 & \textbf{\textcolor{red}{0.8575}} & 0.7896 & 0.7831 & \underline{\textcolor{blue}{0.8028}} & 0.7584 & \textbf{\textcolor{red}{0.8339}} & 0.7507 & 0.7521 & \underline{\textcolor{blue}{0.7705}} \\
 & LPIPS$\downarrow$ & 0.3226 & 0.2275 & 0.2577 & \underline{\textcolor{blue}{0.1891}} & \textbf{\textcolor{red}{0.1481}} & 0.3367 & 0.2577 & 0.2128 & \underline{\textcolor{blue}{0.2087}} & \textbf{\textcolor{red}{0.1556}} \\
 & DISTS$\downarrow$ & 0.1689 & 0.1416 & 0.1309 & \underline{\textcolor{blue}{0.1005}} & \textbf{\textcolor{red}{0.0752}} & 0.1762 & 0.1430 & 0.1267 & \underline{\textcolor{blue}{0.1070}} & \textbf{\textcolor{red}{0.0801}} \\
 & tLPIPS$\downarrow$ & 0.0239 & 0.0160 & 0.0104 & \underline{\textcolor{blue}{0.0099}} & \textbf{\textcolor{red}{0.0083}} & 0.0228 & 0.0186 & \textbf{\textcolor{red}{0.0114}} & \underline{\textcolor{blue}{0.0116}} & \textbf{\textcolor{red}{0.0114}} \\
 & tOF$\downarrow$ & 0.2219 & \underline{\textcolor{blue}{0.1411}} & 0.2116 & 0.2365 & \textbf{\textcolor{red}{0.1324}} & 0.3658 & \underline{\textcolor{blue}{0.2346}} & 0.3060 & 0.3021 & \textbf{\textcolor{red}{0.2278}} \\
\midrule
\multirow{6}{*}{$s=2.5$} & PSNR$\uparrow$ & 26.96 & \textbf{\textcolor{red}{28.77}} & 26.34 & 26.16 & \underline{\textcolor{blue}{27.55}} & 25.78 & \textbf{\textcolor{red}{27.68}} & 24.70 & 25.20 & \underline{\textcolor{blue}{26.29}} \\
 & SSIM$\uparrow$ & 0.7900 & \textbf{\textcolor{red}{0.8426}} & 0.7944 & 0.7786 & \underline{\textcolor{blue}{0.8134}} & 0.7633 & \textbf{\textcolor{red}{0.8203}} & 0.7507 & 0.7479 & \underline{\textcolor{blue}{0.7822}} \\
 & LPIPS$\downarrow$ & 0.3131 & 0.2065 & 0.2198 & \underline{\textcolor{blue}{0.1911}} & \textbf{\textcolor{red}{0.1487}} & 0.3248 & 0.2651 & 0.2222 & \underline{\textcolor{blue}{0.2108}} & \textbf{\textcolor{red}{0.1575}} \\
 & DISTS$\downarrow$ & 0.1649 & 0.1224 & 0.1169 & \underline{\textcolor{blue}{0.0992}} & \textbf{\textcolor{red}{0.0809}} & 0.1693 & 0.1258 & 0.1132 & \underline{\textcolor{blue}{0.1057}} & \textbf{\textcolor{red}{0.0830}} \\
 & tLPIPS$\downarrow$ & 0.0200 & 0.0143 & \underline{\textcolor{blue}{0.0093}} & 0.0099 & \textbf{\textcolor{red}{0.0090}} & 0.0222 & 0.0176 & 0.0126 & \underline{\textcolor{blue}{0.0116}} & \textbf{\textcolor{red}{0.0115}} \\
 & tOF$\downarrow$ & 0.2078 & \underline{\textcolor{blue}{0.1491}} & 0.2066 & 0.2392 & \textbf{\textcolor{red}{0.1248}} & 0.3316 & \underline{\textcolor{blue}{0.2397}} & 0.3053 & 0.3037 & \textbf{\textcolor{red}{0.2306}} \\
\midrule
\multirow{6}{*}{$s=3$} & PSNR$\uparrow$ & 26.71 & \textbf{\textcolor{red}{28.92}} & 26.13 & 25.97 & \underline{\textcolor{blue}{27.28}} & 25.60 & \textbf{\textcolor{red}{27.79}} & 24.51 & 25.07 & \underline{\textcolor{blue}{26.06}} \\
 & SSIM$\uparrow$ & 0.7879 & \textbf{\textcolor{red}{0.8484}} & 0.7885 & 0.7707 & \underline{\textcolor{blue}{0.8076}} & 0.7623 & \textbf{\textcolor{red}{0.8266}} & 0.7435 & 0.7412 & \underline{\textcolor{blue}{0.7771}} \\
 & LPIPS$\downarrow$ & 0.3183 & 0.2466 & 0.2062 & \underline{\textcolor{blue}{0.1960}} & \textbf{\textcolor{red}{0.1474}} & 0.3286 & 0.2701 & \underline{\textcolor{blue}{0.2138}} & 0.2154 & \textbf{\textcolor{red}{0.1594}} \\
 & DISTS$\downarrow$ & 0.1645 & 0.1504 & 0.1117 & \underline{\textcolor{blue}{0.0997}} & \textbf{\textcolor{red}{0.0782}} & 0.1661 & 0.1534 & 0.1091 & \underline{\textcolor{blue}{0.1061}} & \textbf{\textcolor{red}{0.0791}} \\
 & tLPIPS$\downarrow$ & 0.0202 & 0.0180 & \underline{\textcolor{blue}{0.0093}} & 0.0099 & \textbf{\textcolor{red}{0.0081}} & 0.0228 & 0.0207 & 0.0128 & \underline{\textcolor{blue}{0.0117}} & \textbf{\textcolor{red}{0.0115}} \\
 & tOF$\downarrow$ & 0.1957 & \underline{\textcolor{blue}{0.1549}} & 0.2069 & 0.2397 & \textbf{\textcolor{red}{0.1225}} & 0.3140 & \underline{\textcolor{blue}{0.2338}} & 0.3062 & 0.3046 & \textbf{\textcolor{red}{0.2276}} \\
\midrule
\multirow{6}{*}{$s=3.5$} & PSNR$\uparrow$ & 26.22 & \textbf{\textcolor{red}{27.74}} & 25.92 & 25.78 & \underline{\textcolor{blue}{26.92}} & 25.27 & \textbf{\textcolor{red}{26.89}} & 24.35 & 24.93 & \underline{\textcolor{blue}{25.77}} \\
 & SSIM$\uparrow$ & 0.7769 & \textbf{\textcolor{red}{0.8117}} & 0.7798 & 0.7628 & \underline{\textcolor{blue}{0.7963}} & 0.7531 & \textbf{\textcolor{red}{0.7904}} & 0.7353 & 0.7347 & \underline{\textcolor{blue}{0.7667}} \\
 & LPIPS$\downarrow$ & 0.3229 & 0.2417 & 0.2019 & \underline{\textcolor{blue}{0.2011}} & \textbf{\textcolor{red}{0.1478}} & 0.3310 & 0.2905 & \underline{\textcolor{blue}{0.2123}} & 0.2196 & \textbf{\textcolor{red}{0.1609}} \\
 & DISTS$\downarrow$ & 0.1632 & 0.1393 & 0.1093 & \underline{\textcolor{blue}{0.1005}} & \textbf{\textcolor{red}{0.0769}} & 0.1639 & 0.1449 & 0.1077 & \underline{\textcolor{blue}{0.1066}} & \textbf{\textcolor{red}{0.0784}} \\
 & tLPIPS$\downarrow$ & 0.0205 & 0.0156 & \underline{\textcolor{blue}{0.0093}} & 0.0102 & \textbf{\textcolor{red}{0.0081}} & 0.0232 & 0.0198 & 0.0157 & \underline{\textcolor{blue}{0.0118}} & \textbf{\textcolor{red}{0.0115}} \\
 & tOF$\downarrow$ & 0.1918 & \underline{\textcolor{blue}{0.1539}} & 0.2078 & 0.2465 & \textbf{\textcolor{red}{0.1239}} & 0.3069 & \underline{\textcolor{blue}{0.2481}} & 0.3074 & 0.3089 & \textbf{\textcolor{red}{0.2268}} \\
\midrule
\multirow{6}{*}{$s=4$} & PSNR$\uparrow$ & \underline{\textcolor{blue}{26.88}} & \textbf{\textcolor{red}{28.40}} & 25.76 & 25.59 & 26.57 & \underline{\textcolor{blue}{25.80}} & \textbf{\textcolor{red}{27.39}} & 24.18 & 24.80 & 25.51 \\
 & SSIM$\uparrow$ & 0.7863 & \textbf{\textcolor{red}{0.8329}} & 0.7734 & 0.7549 & \underline{\textcolor{blue}{0.7874}} & \underline{\textcolor{blue}{0.7627}} & \textbf{\textcolor{red}{0.8128}} & 0.7270 & 0.7284 & 0.7563 \\
 & LPIPS$\downarrow$ & 0.3154 & 0.2742 & \underline{\textcolor{blue}{0.2018}} & 0.2064 & \textbf{\textcolor{red}{0.1515}} & 0.3226 & 0.2943 & \underline{\textcolor{blue}{0.2137}} & 0.2238 & \textbf{\textcolor{red}{0.1643}} \\
 & DISTS$\downarrow$ & 0.1701 & 0.1623 & 0.1092 & \underline{\textcolor{blue}{0.1010}} & \textbf{\textcolor{red}{0.0757}} & 0.1701 & 0.1653 & 0.1082 & \underline{\textcolor{blue}{0.1067}} & \textbf{\textcolor{red}{0.0773}} \\
 & tLPIPS$\downarrow$ & 0.0204 & 0.0195 & \underline{\textcolor{blue}{0.0093}} & 0.0104 & \textbf{\textcolor{red}{0.0082}} & 0.0230 & 0.0221 & 0.0192 & \underline{\textcolor{blue}{0.0119}} & \textbf{\textcolor{red}{0.0107}} \\
 & tOF$\downarrow$ & 0.1851 & \underline{\textcolor{blue}{0.1548}} & 0.2085 & 0.2533 & \textbf{\textcolor{red}{0.1272}} & 0.2949 & \underline{\textcolor{blue}{0.2617}} & 0.3089 & 0.3119 & \textbf{\textcolor{red}{0.2265}} \\
\midrule
\multirow{6}{*}{$s=5$} & PSNR$\uparrow$ & \underline{\textcolor{blue}{26.50}} & \textbf{\textcolor{red}{27.70}} & 25.19 & 24.95 & 25.69 & \underline{\textcolor{blue}{25.54}} & \textbf{\textcolor{red}{26.85}} & 23.79 & 24.28 & 24.78 \\
 & SSIM$\uparrow$ & \underline{\textcolor{blue}{0.7728}} & \textbf{\textcolor{red}{0.8127}} & 0.7447 & 0.7251 & 0.7525 & \underline{\textcolor{blue}{0.7523}} & \textbf{\textcolor{red}{0.7949}} & 0.7042 & 0.7026 & 0.7267 \\
 & LPIPS$\downarrow$ & 0.3288 & 0.3065 & \underline{\textcolor{blue}{0.2195}} & 0.2328 & \textbf{\textcolor{red}{0.1676}} & 0.3342 & 0.3224 & \underline{\textcolor{blue}{0.2296}} & 0.2484 & \textbf{\textcolor{red}{0.1796}} \\
 & DISTS$\downarrow$ & 0.1779 & 0.1760 & 0.1147 & \underline{\textcolor{blue}{0.1089}} & \textbf{\textcolor{red}{0.0822}} & 0.1772 & 0.1784 & \underline{\textcolor{blue}{0.1137}} & 0.1143 & \textbf{\textcolor{red}{0.0833}} \\
 & tLPIPS$\downarrow$ & 0.0203 & 0.0209 & \underline{\textcolor{blue}{0.0095}} & 0.0107 & \textbf{\textcolor{red}{0.0079}} & 0.0228 & 0.0233 & 0.0188 & \underline{\textcolor{blue}{0.0123}} & \textbf{\textcolor{red}{0.0114}} \\
 & tOF$\downarrow$ & 0.1839 & \underline{\textcolor{blue}{0.1766}} & 0.2111 & 0.2534 & \textbf{\textcolor{red}{0.1363}} & 0.2900 & \underline{\textcolor{blue}{0.2714}} & 0.3111 & 0.3179 & \textbf{\textcolor{red}{0.2314}} \\
\midrule
\multirow{6}{*}{$s=6$} & PSNR$\uparrow$ & \underline{\textcolor{blue}{25.55}} & \textbf{\textcolor{red}{26.98}} & 24.86 & 24.36 & 24.85 & \underline{\textcolor{blue}{24.81}} & \textbf{\textcolor{red}{26.28}} & 23.61 & 23.78 & 24.09 \\
 & SSIM$\uparrow$ & \underline{\textcolor{blue}{0.7480}} & \textbf{\textcolor{red}{0.7897}} & 0.7256 & 0.6978 & 0.7182 & \underline{\textcolor{blue}{0.7311}} & \textbf{\textcolor{red}{0.7743}} & 0.6903 & 0.6785 & 0.6950 \\
 & LPIPS$\downarrow$ & 0.3602 & 0.3444 & \underline{\textcolor{blue}{0.2333}} & 0.2538 & \textbf{\textcolor{red}{0.1854}} & 0.3647 & 0.3599 & \underline{\textcolor{blue}{0.2411}} & 0.2680 & \textbf{\textcolor{red}{0.1976}} \\
 & DISTS$\downarrow$ & 0.1876 & 0.1893 & 0.1199 & \underline{\textcolor{blue}{0.1132}} & \textbf{\textcolor{red}{0.0873}} & 0.1871 & 0.1913 & \underline{\textcolor{blue}{0.1172}} & 0.1184 & \textbf{\textcolor{red}{0.0893}} \\
 & tLPIPS$\downarrow$ & 0.0210 & 0.0223 & \underline{\textcolor{blue}{0.0108}} & 0.0114 & \textbf{\textcolor{red}{0.0081}} & 0.0237 & 0.0246 & 0.0189 & \underline{\textcolor{blue}{0.0129}} & \textbf{\textcolor{red}{0.0108}} \\
 & tOF$\downarrow$ & 0.1910 & \underline{\textcolor{blue}{0.1803}} & 0.2130 & 0.2640 & \textbf{\textcolor{red}{0.1460}} & 0.2944 & \underline{\textcolor{blue}{0.2760}} & 0.3118 & 0.3290 & \textbf{\textcolor{red}{0.2380}} \\
\midrule
\multirow{6}{*}{$s=7$} & PSNR$\uparrow$ & 23.97 & \textbf{\textcolor{red}{26.31}} & \underline{\textcolor{blue}{24.44}} & 23.75 & 24.06 & 23.52 & \textbf{\textcolor{red}{25.73}} & 23.31 & 23.23 & \underline{\textcolor{blue}{23.74}} \\
 & SSIM$\uparrow$ & \underline{\textcolor{blue}{0.7149}} & \textbf{\textcolor{red}{0.7661}} & 0.7037 & 0.6689 & 0.7012 & \underline{\textcolor{blue}{0.7017}} & \textbf{\textcolor{red}{0.7532}} & 0.6729 & 0.6514 & 0.6844 \\
 & LPIPS$\downarrow$ & 0.3990 & 0.3890 & \underline{\textcolor{blue}{0.2462}} & 0.2794 & \textbf{\textcolor{red}{0.2051}} & 0.4024 & 0.4044 & \underline{\textcolor{blue}{0.2532}} & 0.2928 & \textbf{\textcolor{red}{0.2164}} \\
 & DISTS$\downarrow$ & 0.1964 & 0.2048 & 0.1243 & \underline{\textcolor{blue}{0.1202}} & \textbf{\textcolor{red}{0.0941}} & 0.1960 & 0.2068 & \underline{\textcolor{blue}{0.1208}} & 0.1254 & \textbf{\textcolor{red}{0.0966}} \\
 & tLPIPS$\downarrow$ & 0.0221 & 0.0239 & \underline{\textcolor{blue}{0.0117}} & 0.0123 & \textbf{\textcolor{red}{0.0093}} & 0.0246 & 0.0263 & 0.0191 & \underline{\textcolor{blue}{0.0137}} & \textbf{\textcolor{red}{0.0110}} \\
 & tOF$\downarrow$ & 0.2035 & \underline{\textcolor{blue}{0.1955}} & 0.2147 & 0.2744 & \textbf{\textcolor{red}{0.1546}} & 0.3018 & \underline{\textcolor{blue}{0.2753}} & 0.3133 & 0.3412 & \textbf{\textcolor{red}{0.2440}} \\
\midrule
\multirow{6}{*}{$s=8$} & PSNR$\uparrow$ & 23.83 & \textbf{\textcolor{red}{25.59}} & 23.90 & 23.26 & \underline{\textcolor{blue}{23.99}} & 23.42 & \textbf{\textcolor{red}{25.15}} & 22.91 & 22.83 & \underline{\textcolor{blue}{23.47}} \\
 & SSIM$\uparrow$ & \underline{\textcolor{blue}{0.7025}} & \textbf{\textcolor{red}{0.7445}} & 0.6797 & 0.6484 & 0.6938 & \underline{\textcolor{blue}{0.6912}} & \textbf{\textcolor{red}{0.7340}} & 0.6540 & 0.6342 & 0.6773 \\
 & LPIPS$\downarrow$ & 0.4188 & 0.4240 & \underline{\textcolor{blue}{0.2609}} & 0.3017 & \textbf{\textcolor{red}{0.2230}} & 0.4219 & 0.4372 & \underline{\textcolor{blue}{0.2653}} & 0.3146 & \textbf{\textcolor{red}{0.2336}} \\
 & DISTS$\downarrow$ & 0.2112 & 0.2167 & 0.1307 & \underline{\textcolor{blue}{0.1273}} & \textbf{\textcolor{red}{0.1016}} & 0.2110 & 0.2178 & \underline{\textcolor{blue}{0.1240}} & 0.1325 & \textbf{\textcolor{red}{0.1043}} \\
 & tLPIPS$\downarrow$ & 0.0228 & 0.0238 & \underline{\textcolor{blue}{0.0128}} & 0.0133 & \textbf{\textcolor{red}{0.0114}} & 0.0251 & 0.0261 & 0.0174 & \underline{\textcolor{blue}{0.0147}} & \textbf{\textcolor{red}{0.0119}} \\
 & tOF$\downarrow$ & 0.2057 & \underline{\textcolor{blue}{0.1918}} & 0.2179 & 0.3092 & \textbf{\textcolor{red}{0.1608}} & 0.3000 & \underline{\textcolor{blue}{0.2987}} & 0.3143 & 0.3717 & \textbf{\textcolor{red}{0.2495}} \\
\midrule
\multirow{6}{*}{$s=12$} & PSNR$\uparrow$ & \underline{\textcolor{blue}{22.86}} & \textbf{\textcolor{red}{23.76}} & 22.22 & 21.82 & 22.44 & \underline{\textcolor{blue}{22.61}} & \textbf{\textcolor{red}{23.54}} & 21.63 & 21.43 & 22.16 \\
 & SSIM$\uparrow$ & \underline{\textcolor{blue}{0.6490}} & \textbf{\textcolor{red}{0.6780}} & 0.6093 & 0.5831 & 0.6114 & \underline{\textcolor{blue}{0.6441}} & \textbf{\textcolor{red}{0.6730}} & 0.5986 & 0.5713 & 0.6035 \\
 & LPIPS$\downarrow$ & 0.4874 & 0.5399 & \underline{\textcolor{blue}{0.3291}} & 0.3763 & \textbf{\textcolor{red}{0.2837}} & 0.4895 & 0.5453 & \underline{\textcolor{blue}{0.3422}} & 0.3875 & \textbf{\textcolor{red}{0.2954}} \\
 & DISTS$\downarrow$ & 0.2653 & 0.2647 & 0.1647 & \underline{\textcolor{blue}{0.1497}} & \textbf{\textcolor{red}{0.1344}} & 0.2668 & 0.2655 & 0.1651 & \underline{\textcolor{blue}{0.1546}} & \textbf{\textcolor{red}{0.1359}} \\
 & tLPIPS$\downarrow$ & 0.0244 & 0.0273 & 0.0173 & \underline{\textcolor{blue}{0.0167}} & \textbf{\textcolor{red}{0.0153}} & 0.0266 & 0.0296 & 0.0244 & \underline{\textcolor{blue}{0.0179}} & \textbf{\textcolor{red}{0.0178}} \\
 & tOF$\downarrow$ & 0.2596 & \underline{\textcolor{blue}{0.2094}} & 0.2244 & 0.3748 & \textbf{\textcolor{red}{0.2013}} & 0.3219 & \underline{\textcolor{blue}{0.3151}} & 0.3189 & 0.4361 & \textbf{\textcolor{red}{0.2838}} \\
\bottomrule
\end{tabular}%
}
\end{table*}

%% file: tabs/table_s2.tex
\begin{table}[!htp]
\centering
\caption{Full quantitative comparison on GoPro~\cite{nah2017deep} across temporal scales $r$ at a fixed spatial scale $s=4$.}\label{tab:supp_rsweep}
\scriptsize
\setlength{\tabcolsep}{2.5pt}
\renewcommand{\arraystretch}{0.92}
\resizebox{\columnwidth}{!}{%
\begin{tabular}{ll*{5}{c}}
\toprule
Scale & Metric & BF-STVSR$^\dagger$ & V$^3{}^\dagger$ & SeedVR2+RIFE & OSDEnhancer & \textbf{CanoST} \\
\midrule
\multirow{6}{*}{$r=2$} & PSNR$\uparrow$ & \underline{\textcolor{blue}{27.07}} & \textbf{\textcolor{red}{28.49}} & 26.45 & 25.76 & 26.86 \\
 & SSIM$\uparrow$ & 0.7895 & \textbf{\textcolor{red}{0.8352}} & 0.7891 & 0.7647 & \underline{\textcolor{blue}{0.7937}} \\
 & LPIPS$\downarrow$ & 0.3140 & 0.2697 & 0.1970 & \underline{\textcolor{blue}{0.1955}} & \textbf{\textcolor{red}{0.1483}} \\
 & DISTS$\downarrow$ & 0.1703 & 0.1620 & 0.1129 & \underline{\textcolor{blue}{0.0976}} & \textbf{\textcolor{red}{0.0751}} \\
 & tLPIPS$\downarrow$ & 0.0178 & 0.0181 & \underline{\textcolor{blue}{0.0084}} & 0.0095 & \textbf{\textcolor{red}{0.0059}} \\
 & tOF$\downarrow$ & 0.1459 & \textbf{\textcolor{red}{0.0963}} & 0.1602 & 0.2113 & \underline{\textcolor{blue}{0.0971}} \\
\midrule
\multirow{6}{*}{$r=3$} & PSNR$\uparrow$ & \underline{\textcolor{blue}{27.01}} & \textbf{\textcolor{red}{28.46}} & 26.15 & 25.50 & 26.73 \\
 & SSIM$\uparrow$ & 0.7886 & \textbf{\textcolor{red}{0.8343}} & 0.7831 & 0.7538 & \underline{\textcolor{blue}{0.7891}} \\
 & LPIPS$\downarrow$ & 0.3145 & 0.2709 & \underline{\textcolor{blue}{0.1985}} & 0.2031 & \textbf{\textcolor{red}{0.1492}} \\
 & DISTS$\downarrow$ & 0.1702 & 0.1617 & 0.1103 & \underline{\textcolor{blue}{0.0997}} & \textbf{\textcolor{red}{0.0752}} \\
 & tLPIPS$\downarrow$ & 0.0196 & 0.0188 & \underline{\textcolor{blue}{0.0089}} & 0.0109 & \textbf{\textcolor{red}{0.0072}} \\
 & tOF$\downarrow$ & 0.1599 & \underline{\textcolor{blue}{0.1215}} & 0.1951 & 0.2836 & \textbf{\textcolor{red}{0.1108}} \\
\midrule
\multirow{6}{*}{$r=4$} & PSNR$\uparrow$ & \underline{\textcolor{blue}{26.88}} & \textbf{\textcolor{red}{28.40}} & 25.76 & 25.59 & 26.57 \\
 & SSIM$\uparrow$ & 0.7863 & \textbf{\textcolor{red}{0.8329}} & 0.7734 & 0.7549 & \underline{\textcolor{blue}{0.7874}} \\
 & LPIPS$\downarrow$ & 0.3154 & 0.2742 & \underline{\textcolor{blue}{0.2018}} & 0.2064 & \textbf{\textcolor{red}{0.1515}} \\
 & DISTS$\downarrow$ & 0.1701 & 0.1623 & 0.1092 & \underline{\textcolor{blue}{0.1010}} & \textbf{\textcolor{red}{0.0757}} \\
 & tLPIPS$\downarrow$ & 0.0204 & 0.0195 & \underline{\textcolor{blue}{0.0093}} & 0.0104 & \textbf{\textcolor{red}{0.0082}} \\
 & tOF$\downarrow$ & 0.1851 & \underline{\textcolor{blue}{0.1548}} & 0.2085 & 0.2533 & \textbf{\textcolor{red}{0.1272}} \\
\midrule
\multirow{6}{*}{$r=6$} & PSNR$\uparrow$ & \underline{\textcolor{blue}{26.41}} & \textbf{\textcolor{red}{28.04}} & 25.00 & 24.58 & 26.15 \\
 & SSIM$\uparrow$ & \underline{\textcolor{blue}{0.7772}} & \textbf{\textcolor{red}{0.8256}} & 0.7522 & 0.7218 & 0.7734 \\
 & LPIPS$\downarrow$ & 0.3182 & 0.2832 & \underline{\textcolor{blue}{0.2064}} & 0.2239 & \textbf{\textcolor{red}{0.1571}} \\
 & DISTS$\downarrow$ & 0.1698 & 0.1631 & 0.1075 & \underline{\textcolor{blue}{0.1059}} & \textbf{\textcolor{red}{0.0762}} \\
 & tLPIPS$\downarrow$ & 0.0220 & 0.0204 & \underline{\textcolor{blue}{0.0135}} & 0.0153 & \textbf{\textcolor{red}{0.0103}} \\
 & tOF$\downarrow$ & 0.2379 & \underline{\textcolor{blue}{0.1951}} & 0.2534 & 0.4337 & \textbf{\textcolor{red}{0.1711}} \\
\midrule
\multirow{6}{*}{$r=8$} & PSNR$\uparrow$ & \underline{\textcolor{blue}{25.80}} & \textbf{\textcolor{red}{27.39}} & 24.18 & 24.80 & 25.51 \\
 & SSIM$\uparrow$ & \underline{\textcolor{blue}{0.7627}} & \textbf{\textcolor{red}{0.8128}} & 0.7270 & 0.7284 & 0.7563 \\
 & LPIPS$\downarrow$ & 0.3226 & 0.2943 & \underline{\textcolor{blue}{0.2137}} & 0.2238 & \textbf{\textcolor{red}{0.1643}} \\
 & DISTS$\downarrow$ & 0.1701 & 0.1653 & 0.1082 & \underline{\textcolor{blue}{0.1067}} & \textbf{\textcolor{red}{0.0773}} \\
 & tLPIPS$\downarrow$ & 0.0230 & 0.0221 & 0.0192 & \underline{\textcolor{blue}{0.0119}} & \textbf{\textcolor{red}{0.0107}} \\
 & tOF$\downarrow$ & 0.2949 & \underline{\textcolor{blue}{0.2617}} & 0.3089 & 0.3119 & \textbf{\textcolor{red}{0.2265}} \\
\midrule
\multirow{6}{*}{$r=12$} & PSNR$\uparrow$ & \underline{\textcolor{blue}{24.63}} & \textbf{\textcolor{red}{25.53}} & 22.84 & 22.51 & 24.29 \\
 & SSIM$\uparrow$ & \underline{\textcolor{blue}{0.7321}} & \textbf{\textcolor{red}{0.7635}} & 0.6808 & 0.6505 & 0.7194 \\
 & LPIPS$\downarrow$ & 0.3345 & 0.3213 & \underline{\textcolor{blue}{0.2277}} & 0.2647 & \textbf{\textcolor{red}{0.1804}} \\
 & DISTS$\downarrow$ & 0.1722 & 0.1701 & \underline{\textcolor{blue}{0.1096}} & 0.1176 & \textbf{\textcolor{red}{0.0801}} \\
 & tLPIPS$\downarrow$ & 0.0246 & 0.0227 & \underline{\textcolor{blue}{0.0224}} & 0.0238 & \textbf{\textcolor{red}{0.0141}} \\
 & tOF$\downarrow$ & 0.3905 & \underline{\textcolor{blue}{0.3553}} & 0.4126 & 0.6305 & \textbf{\textcolor{red}{0.3371}} \\
\midrule
\multirow{6}{*}{$r=16$} & PSNR$\uparrow$ & \underline{\textcolor{blue}{23.61}} & \textbf{\textcolor{red}{24.13}} & 21.77 & 22.89 & 23.25 \\
 & SSIM$\uparrow$ & \underline{\textcolor{blue}{0.7034}} & \textbf{\textcolor{red}{0.7202}} & 0.6411 & 0.6573 & 0.6856 \\
 & LPIPS$\downarrow$ & 0.3499 & 0.3444 & \underline{\textcolor{blue}{0.2427}} & 0.2715 & \textbf{\textcolor{red}{0.1967}} \\
 & DISTS$\downarrow$ & 0.1778 & 0.1752 & \underline{\textcolor{blue}{0.1125}} & 0.1211 & \textbf{\textcolor{red}{0.0827}} \\
 & tLPIPS$\downarrow$ & 0.0256 & 0.0298 & 0.0212 & \underline{\textcolor{blue}{0.0203}} & \textbf{\textcolor{red}{0.0163}} \\
 & tOF$\downarrow$ & \underline{\textcolor{blue}{0.4803}} & 0.4897 & 0.5171 & 0.4921 & \textbf{\textcolor{red}{0.4390}} \\
\bottomrule
\end{tabular}%
}
\end{table}

%% file: tabs/table_s3.tex
\begin{table*}[!tp]
\centering
\caption{Quantitative comparison of spatial-only restoration at $s=4$ and $r=1$. GoPro inputs are sampled at 30\,fps.}\label{tab:supp_r1}
\scriptsize
\setlength{\tabcolsep}{2.5pt}
\renewcommand{\arraystretch}{0.9}
\resizebox{0.8\textwidth}{!}{%
\begin{tabular}{ll*{2}{c}@{\hspace{4pt}}*{4}{c}@{\hspace{4pt}}*{3}{c}}
\toprule
& \multirow{2}{*}{Metric} & \multicolumn{2}{c}{C-STVSR} & \multicolumn{4}{c}{Generative VSR} & \multicolumn{3}{c}{Generative C-STVSR} \\
\cmidrule(lr){3-4} \cmidrule(lr){5-8} \cmidrule(lr){9-11}
 & & BF-STVSR$^\dagger$ & V$^3{}^\dagger$ & SeedVR2 & DOVE & FlashVSR & SwiftVR & VEnhancer & OSDEnhancer & CanoST \\
\midrule
\multirow{6}{*}{\rotatebox[origin=c]{90}{\begin{tabular}{@{}c@{}}GoPro\\$s=4$, $r=1$\end{tabular}}} & PSNR$\uparrow$ & \underline{\textcolor{blue}{27.04}} & \textbf{\textcolor{red}{28.26}} & 24.87 & 25.67 & 21.60 & 22.50 & 21.17 & 24.99 & 26.44 \\
 & SSIM$\uparrow$ & \underline{\textcolor{blue}{0.7877}} & \textbf{\textcolor{red}{0.8275}} & 0.7445 & 0.7610 & 0.5822 & 0.6255 & 0.6130 & 0.7500 & 0.7765 \\
 & LPIPS$\downarrow$ & 0.3174 & 0.2887 & \underline{\textcolor{blue}{0.2140}} & 0.2368 & 0.2912 & 0.2915 & 0.4249 & 0.2172 & \textbf{\textcolor{red}{0.1597}} \\
 & DISTS$\downarrow$ & 0.1679 & 0.1632 & 0.1093 & 0.1257 & 0.1303 & 0.1333 & 0.2037 & \underline{\textcolor{blue}{0.0988}} & \textbf{\textcolor{red}{0.0757}} \\
 & tLPIPS$\downarrow$ & 0.0182 & 0.0173 & 0.0268 & \underline{\textcolor{blue}{0.0152}} & 0.0222 & 0.0331 & 0.0365 & 0.0154 & \textbf{\textcolor{red}{0.0090}} \\
 & tOF$\downarrow$ & 0.4593 & \textbf{\textcolor{red}{0.4256}} & 0.4836 & 0.5638 & 1.3328 & 2.8748 & 1.2610 & 0.6680 & \underline{\textcolor{blue}{0.4426}} \\
\midrule
\multirow{6}{*}{\rotatebox[origin=c]{90}{\begin{tabular}{@{}c@{}}UDM10\\$s=4$, $r=1$\end{tabular}}} & PSNR$\uparrow$ & 29.10 & \textbf{\textcolor{red}{30.39}} & 28.19 & 28.89 & 25.11 & 26.94 & 22.29 & 28.65 & \underline{\textcolor{blue}{30.31}} \\
 & SSIM$\uparrow$ & 0.8157 & \underline{\textcolor{blue}{0.8472}} & 0.7818 & 0.8166 & 0.7096 & 0.7902 & 0.6761 & 0.8419 & \textbf{\textcolor{red}{0.8686}} \\
 & LPIPS$\downarrow$ & 0.2592 & 0.2196 & 0.1653 & \underline{\textcolor{blue}{0.1498}} & 0.2162 & 0.1986 & 0.3481 & 0.1505 & \textbf{\textcolor{red}{0.1221}} \\
 & DISTS$\downarrow$ & 0.1635 & 0.1398 & 0.0937 & 0.0887 & 0.1148 & 0.1050 & 0.1750 & \underline{\textcolor{blue}{0.0825}} & \textbf{\textcolor{red}{0.0685}} \\
 & tLPIPS$\downarrow$ & 0.0188 & 0.0162 & 0.0139 & \textbf{\textcolor{red}{0.0085}} & 0.0108 & 0.0177 & 0.0276 & 0.0093 & \underline{\textcolor{blue}{0.0086}} \\
 & tOF$\downarrow$ & 1.0223 & 1.2956 & \underline{\textcolor{blue}{0.4829}} & 0.5244 & 0.5199 & 0.9999 & 0.5570 & 0.5607 & \textbf{\textcolor{red}{0.3258}} \\
\midrule
\multirow{6}{*}{\rotatebox[origin=c]{90}{\begin{tabular}{@{}c@{}}SPMCS\\$s=4$, $r=1$\end{tabular}}} & PSNR$\uparrow$ & 24.89 & \textbf{\textcolor{red}{26.84}} & 24.80 & 25.11 & 22.71 & 23.69 & 19.52 & 24.84 & \underline{\textcolor{blue}{26.27}} \\
 & SSIM$\uparrow$ & 0.7095 & \textbf{\textcolor{red}{0.7686}} & 0.7081 & 0.7184 & 0.5899 & 0.6494 & 0.4913 & 0.7102 & \underline{\textcolor{blue}{0.7487}} \\
 & LPIPS$\downarrow$ & 0.3626 & 0.3139 & \underline{\textcolor{blue}{0.1664}} & 0.1827 & 0.2426 & 0.2206 & 0.3993 & 0.1890 & \textbf{\textcolor{red}{0.1588}} \\
 & DISTS$\downarrow$ & 0.2098 & 0.1833 & 0.1129 & 0.1182 & 0.1507 & 0.1265 & 0.1897 & \underline{\textcolor{blue}{0.1091}} & \textbf{\textcolor{red}{0.0926}} \\
 & tLPIPS$\downarrow$ & 0.0255 & 0.0093 & 0.0071 & 0.0061 & 0.0100 & 0.0159 & 0.0120 & \underline{\textcolor{blue}{0.0059}} & \textbf{\textcolor{red}{0.0057}} \\
 & tOF$\downarrow$ & 0.1164 & \textbf{\textcolor{red}{0.0807}} & 0.1417 & 0.1468 & 0.1363 & 0.4064 & 0.1763 & 0.1606 & \underline{\textcolor{blue}{0.0817}} \\
\midrule
\multirow{6}{*}{\rotatebox[origin=c]{90}{\begin{tabular}{@{}c@{}}YouHQ40\\$s=4$, $r=1$\end{tabular}}} & PSNR$\uparrow$ & 26.89 & \textbf{\textcolor{red}{28.57}} & 24.71 & 26.69 & 23.13 & 24.35 & 21.31 & 26.23 & \underline{\textcolor{blue}{27.70}} \\
 & SSIM$\uparrow$ & 0.7656 & \textbf{\textcolor{red}{0.8089}} & 0.7078 & 0.7585 & 0.6140 & 0.6804 & 0.5980 & 0.7622 & \underline{\textcolor{blue}{0.7854}} \\
 & LPIPS$\downarrow$ & 0.3184 & 0.2769 & 0.2083 & 0.1932 & 0.2588 & 0.2213 & 0.3767 & \underline{\textcolor{blue}{0.1906}} & \textbf{\textcolor{red}{0.1577}} \\
 & DISTS$\downarrow$ & 0.1516 & 0.1366 & 0.1097 & 0.0976 & 0.1191 & 0.0982 & 0.1676 & \underline{\textcolor{blue}{0.0846}} & \textbf{\textcolor{red}{0.0668}} \\
 & tLPIPS$\downarrow$ & 0.0306 & 0.0175 & 0.0175 & 0.0129 & \textbf{\textcolor{red}{0.0124}} & 0.0195 & 0.0297 & 0.0131 & \underline{\textcolor{blue}{0.0127}} \\
 & tOF$\downarrow$ & 1.2826 & \textbf{\textcolor{red}{0.4531}} & 0.6826 & 0.5851 & 0.8685 & 1.2766 & 0.7560 & 0.5570 & \underline{\textcolor{blue}{0.4942}} \\
\bottomrule
\end{tabular}%
}
\end{table*}

%% file: tabs/table_s5.tex
\begin{table*}[!tp]
\centering
\caption{Quantitative comparison on real-world datasets at $s=4$ with $r\in\{1,2\}$.}
\label{tab:supp_real}
\scriptsize
\setlength{\tabcolsep}{2.5pt}
\renewcommand{\arraystretch}{0.9}
\resizebox{\textwidth}{!}{%
\begin{tabular}{l|l|*{6}{c}|*{6}{c}|*{2}{c}}
\toprule
\multirow{3}{*}{Scale} & \multirow{3}{*}{Method} & \multicolumn{6}{c|}{RealVSR} & \multicolumn{6}{c|}{MVSR4x} & \multicolumn{2}{c}{VideoLQ} \\
 & & \multicolumn{6}{c|}{\hrulefill} & \multicolumn{6}{c|}{\hrulefill} & \multicolumn{2}{c}{\hrulefill} \\
 & & PSNR$\uparrow$ & SSIM$\uparrow$ & LPIPS$\downarrow$ & DISTS$\downarrow$ & tLPIPS$\downarrow$ & tOF$\downarrow$ & PSNR$\uparrow$ & SSIM$\uparrow$ & LPIPS$\downarrow$ & DISTS$\downarrow$ & tLPIPS$\downarrow$ & tOF$\downarrow$ & MUSIQ$\uparrow$ & CLIP-IQA$\uparrow$ \\
\midrule
\multirow{9}{*}{\rotatebox[origin=c]{90}{$s=4$, $r=1$}} & BF-STVSR$^\dagger$ & \underline{\textcolor{blue}{22.73}} & 0.7182 & 0.2900 & 0.1572 & 0.0189 & \underline{\textcolor{blue}{0.2052}} & \textbf{\textcolor{red}{23.08}} & \textbf{\textcolor{red}{0.7623}} & 0.4152 & 0.3025 & 0.0261 & 1.2745 & 31.85 & 0.2070 \\
 & V$^3{}^\dagger$ & \textbf{\textcolor{red}{22.97}} & \textbf{\textcolor{red}{0.7478}} & 0.2993 & 0.1479 & 0.0240 & \textbf{\textcolor{red}{0.1944}} & 22.88 & \underline{\textcolor{blue}{0.7587}} & 0.3992 & 0.2719 & 0.0219 & 1.0259 & 30.40 & 0.2375 \\
\cmidrule(lr){2-16}
 & SeedVR2 & 21.96 & 0.6983 & \underline{\textcolor{blue}{0.1809}} & \underline{\textcolor{blue}{0.1003}} & \textbf{\textcolor{red}{0.0163}} & 0.3409 & 22.77 & 0.7573 & 0.3487 & 0.2260 & \textbf{\textcolor{red}{0.0192}} & \textbf{\textcolor{red}{0.9396}} & 37.09 & 0.2253 \\
 & DOVE & 22.33 & \underline{\textcolor{blue}{0.7218}} & 0.1867 & \textbf{\textcolor{red}{0.0990}} & 0.0177 & 0.3133 & 22.42 & 0.7482 & 0.3465 & 0.2367 & 0.0199 & 1.8334 & 44.86 & 0.2908 \\
 & FlashVSR & 19.55 & 0.5314 & 0.2385 & 0.1254 & 0.0205 & 0.6751 & 22.47 & 0.7232 & \textbf{\textcolor{red}{0.3353}} & \textbf{\textcolor{red}{0.2160}} & \underline{\textcolor{blue}{0.0198}} & 1.2248 & \textbf{\textcolor{red}{55.72}} & \textbf{\textcolor{red}{0.4262}} \\
 & SwiftVR & 19.96 & 0.6019 & 0.2156 & 0.1215 & 0.0265 & 0.9299 & 22.31 & 0.7107 & 0.3719 & \underline{\textcolor{blue}{0.2190}} & 0.0279 & 1.7126 & \underline{\textcolor{blue}{55.52}} & \underline{\textcolor{blue}{0.3773}} \\
\cmidrule(lr){2-16}
 & VEnhancer & 16.37 & 0.3905 & 0.3707 & 0.1845 & 0.0256 & 0.7295 & 21.68 & 0.7354 & 0.4359 & 0.2840 & 0.0337 & 3.1428 & 35.40 & 0.2755 \\
 & OSDEnhancer & 21.75 & 0.7081 & 0.1935 & 0.1069 & 0.0180 & 0.3518 & 22.67 & 0.7551 & 0.3498 & 0.2332 & 0.0247 & 3.1166 & 44.63 & 0.3350 \\
 & CanoST & 21.68 & 0.7002 & \textbf{\textcolor{red}{0.1759}} & 0.1008 & \underline{\textcolor{blue}{0.0176}} & 0.3286 & \underline{\textcolor{blue}{22.96}} & 0.7563 & \underline{\textcolor{blue}{0.3435}} & 0.2282 & 0.0230 & \underline{\textcolor{blue}{0.9767}} & 44.68 & 0.3348 \\
\midrule
\multirow{6}{*}{\rotatebox[origin=c]{90}{$s=4$, $r=2$}} & BF-STVSR$^\dagger$ & \underline{\textcolor{blue}{21.87}} & \underline{\textcolor{blue}{0.6777}} & 0.2957 & 0.1594 & 0.0293 & 0.8278 & \underline{\textcolor{blue}{23.03}} & \textbf{\textcolor{red}{0.7620}} & 0.4141 & 0.3050 & 0.0285 & 1.2424 & 30.22 & 0.2087 \\
 & V$^3{}^\dagger$ & \textbf{\textcolor{red}{22.06}} & \textbf{\textcolor{red}{0.6997}} & 0.3157 & 0.1496 & 0.0328 & \textbf{\textcolor{red}{0.8209}} & 22.82 & \underline{\textcolor{blue}{0.7610}} & 0.3944 & 0.2775 & \underline{\textcolor{blue}{0.0275}} & 1.2300 & 28.49 & 0.2111 \\
\cmidrule(lr){2-16}
 & SeedVR2+RIFE & 20.55 & 0.6361 & 0.1964 & 0.1079 & \underline{\textcolor{blue}{0.0250}} & 0.8635 & \textbf{\textcolor{red}{23.12}} & 0.7585 & 0.3500 & 0.2280 & 0.0289 & \underline{\textcolor{blue}{1.1662}} & 37.11 & 0.2312 \\
\cmidrule(lr){2-16}
 & VEnhancer & 16.16 & 0.3845 & 0.3704 & 0.1812 & 0.0325 & 0.9305 & 21.06 & 0.7272 & 0.4392 & 0.2819 & 0.0357 & 5.2323 & 33.37 & 0.2732 \\
 & OSDEnhancer & 20.85 & 0.6422 & \underline{\textcolor{blue}{0.1924}} & \underline{\textcolor{blue}{0.1069}} & 0.0258 & 0.8904 & 22.63 & 0.7534 & \underline{\textcolor{blue}{0.3426}} & \underline{\textcolor{blue}{0.2148}} & 0.0283 & 3.1372 & \textbf{\textcolor{red}{45.33}} & \textbf{\textcolor{red}{0.3484}} \\
 & CanoST & 20.79 & 0.6444 & \textbf{\textcolor{red}{0.1846}} & \textbf{\textcolor{red}{0.1006}} & \textbf{\textcolor{red}{0.0246}} & \underline{\textcolor{blue}{0.8259}} & 22.88 & 0.7571 & \textbf{\textcolor{red}{0.3419}} & \textbf{\textcolor{red}{0.2141}} & \textbf{\textcolor{red}{0.0265}} & \textbf{\textcolor{red}{1.1240}} & \underline{\textcolor{blue}{44.21}} & \underline{\textcolor{blue}{0.3337}} \\
\bottomrule
\end{tabular}%
}
\end{table*}

%% file: tabs/table_s7.tex
\begin{table}[!htp]
\centering
\caption{Comparison with SeedVR2~\cite{wang2026seedvr2} cascades using different VFI methods on GoPro at $s=4$, including the generative LDF-VFI~\cite{peng2026ldfvfi}.}
\label{tab:supp_ldfvfi}
\scriptsize
\setlength{\tabcolsep}{3pt}
\begin{tabular*}{\columnwidth}{@{\extracolsep{\fill}}ll*{4}{c}c@{}}
\toprule
\multirow{2}{*}{Scale} & \multirow{2}{*}{Metric} & \multicolumn{4}{c}{SeedVR2} & \multirow{2}{*}{CanoST} \\
\cmidrule(lr){3-6}
 & & RIFE & EMA-VFI & BiM-VFI & LDF-VFI & \\
\midrule
\multirow{6}{*}{\begin{tabular}{@{}c@{}}$s=4$\\$r=4$\end{tabular}} & PSNR$\uparrow$ & 25.76 & 26.03 & 25.73 & 25.77 & \textbf{26.57} \\
 & SSIM$\uparrow$ & 0.7734 & 0.7764 & 0.7751 & 0.7774 & \textbf{0.7874} \\
 & LPIPS$\downarrow$ & 0.2018 & 0.2100 & 0.2050 & 0.1930 & \textbf{0.1515} \\
 & DISTS$\downarrow$ & 0.1092 & 0.1151 & 0.1111 & 0.1090 & \textbf{0.0757} \\
 & tLPIPS$\downarrow$ & 0.0093 & 0.0195 & 0.0100 & 0.0114 & \textbf{0.0082} \\
 & tOF$\downarrow$ & 0.2085 & 0.1813 & 0.1896 & 0.1978 & \textbf{0.1272} \\
\midrule
\multirow{6}{*}{\begin{tabular}{@{}c@{}}$s=4$\\$r=8$\end{tabular}} & PSNR$\uparrow$ & 24.18 & 24.72 & 24.20 & 24.34 & \textbf{25.51} \\
 & SSIM$\uparrow$ & 0.7270 & 0.7543 & 0.7303 & 0.7388 & \textbf{0.7563} \\
 & LPIPS$\downarrow$ & 0.2137 & 0.2318 & 0.2178 & 0.2043 & \textbf{0.1643} \\
 & DISTS$\downarrow$ & 0.1082 & 0.1224 & 0.1115 & 0.1091 & \textbf{0.0773} \\
 & tLPIPS$\downarrow$ & 0.0192 & 0.0210 & 0.0186 & 0.0192 & \textbf{0.0107} \\
 & tOF$\downarrow$ & 0.3089 & 0.2840 & 0.2859 & 0.2832 & \textbf{0.2265} \\
\bottomrule
\end{tabular*}
\end{table}